\documentclass[10pt]{article}
\usepackage[preprint]{tmlr}
\usepackage{hyperref}
\usepackage{url}
\usepackage{amsmath,amssymb,amsthm}
\usepackage{graphicx}
\usepackage{booktabs}
\usepackage{xcolor}
\usepackage{enumitem}
\usepackage[most]{tcolorbox}
\usepackage{titletoc}
\definecolor{linkblue}{HTML}{2B4A6F}
\hypersetup{colorlinks=true,linkcolor=linkblue,citecolor=linkblue,urlcolor=linkblue}

\definecolor{boxframe}{HTML}{B4B7BB}
\definecolor{boxback}{HTML}{F7F7F8}

\newtheorem{theorem}{Theorem}
\newtheorem{lemma}{Lemma}
\newtheorem{corollary}{Corollary}

\tcolorboxenvironment{theorem}{enhanced,breakable=false,colback=boxback,colframe=boxframe,boxrule=0.4pt,arc=0pt,left=5pt,right=5pt,top=3pt,bottom=3pt}
\tcolorboxenvironment{lemma}{enhanced,breakable=false,colback=boxback,colframe=boxframe,boxrule=0.4pt,arc=0pt,left=5pt,right=5pt,top=3pt,bottom=3pt}
\tcolorboxenvironment{corollary}{enhanced,breakable=false,colback=boxback,colframe=boxframe,boxrule=0.4pt,arc=0pt,left=5pt,right=5pt,top=3pt,bottom=3pt}

\newcommand{\E}{\mathbb{E}}
\newcommand{\MMD}{\mathrm{MMD}}
\newcommand{\Hk}{\mathcal{H}}
\newcommand{\acc}{\mathrm{acc}}
\newcommand{\Nsat}{N_{\mathrm{sat}}}

\title{How Much Source Data Does Distribution Matching Need?}

\author{\name Guang Li, Takahiro Ogawa \& Miki Haseyama \\ \addr Hokkaido University \quad \texttt{\upshape\{guang, ogawa, mhaseyama\}@lmd.ist.hokudai.ac.jp}}

\def\month{MM}
\def\year{YYYY}
\def\openreview{\url{https://openreview.net/forum?id=XXXX}}

\begin{document}

\maketitle

\begin{abstract}
Most studies of dataset distillation vary the number of synthetic images while using the full source dataset. We ask how many source images distribution matching (DM) needs for a given number of synthetic images per class, and what determines this amount. In our main CIFAR-10 configuration, the fitted test accuracy comes within 0.5 percentage points of its ceiling at about 10\% of the training set for 10 synthetic images per class and at about 25\% for 50. From 5 to 50 synthetic images per class, this amount increases, although a small synthetic set does not average out the sampling noise of its source and inherits nearly all of it. On the theoretical side, for $n$ synthetic and $N$ randomly sampled source images per class, we show under local regularity conditions that the expected squared kernel discrepancy between an optimal distilled set and the population is $\mathcal{E}_n^2 + c_n/N + o(1/N)$. Here $\mathcal{E}_n^2$ is the smallest squared discrepancy that $n$ synthetic images can reach, and the sampling coefficient $c_n$ is the feature variance along the tangent directions of the set of reachable embeddings, weighted by the curvature of that set. For second-moment matching, we derive $c_n$ in closed form, in agreement with simulation on Gaussian data and with measurements on CIFAR-10 features. On the empirical side, the estimated sampling coefficient of DM stays between 92\% and 98\% of the total feature variance from 1 to 50 synthetic images per class, and with five or more, the distilled embedding follows the shift of its own source subset almost one to one. What changes with the size of the synthetic set is the fitted loss of accuracy per unit of squared discrepancy, which rises ninefold from 5 to 50 images per class.
\end{abstract}

\section{Introduction}

Dataset distillation replaces a large training set with a small synthetic set on which a network can be trained to comparable accuracy \citep{wang2018dataset}. Methods match gradients \citep{zhao2021dc,zhao2021dsa}, feature distributions \citep{zhao2023dm}, training trajectories \citep{cazenavette2022mtt,li2024importance} or kernel predictors \citep{nguyen2021kip,zhou2022frepo}, and recent pipelines scale to ImageNet \citep{yin2023sre2l}, use generative models \citep{li2024generative} or compensate the colors of condensed images \citep{wu2025color}. Most studies distill from the full source dataset and report test accuracy as a function of the number of synthetic images per class (IPC).

The full source dataset, however, is rarely necessary, as \citet{xu2024gold} showed by measuring, for six distillation methods including distribution matching and for four datasets, the largest fraction of the source set that can be removed at random before accuracy drops. These measurements establish that the source set is redundant, and they leave open how the distilled set depends on the source size and why the removable fraction differs between IPCs. This motivates the question of this paper: ``\emph{How much source data does a distilled set need, and what determines this amount?}'' For distribution matching, the theory gives the sampling error that a random source subset leaves in the synthetic set as an explicit first-order coefficient. The measurements show that this coefficient is almost the full feature variance at every IPC, while the fitted accuracy cost of a given discrepancy changes with the IPC.

\begin{figure}[t]
\centering
\includegraphics[width=\linewidth]{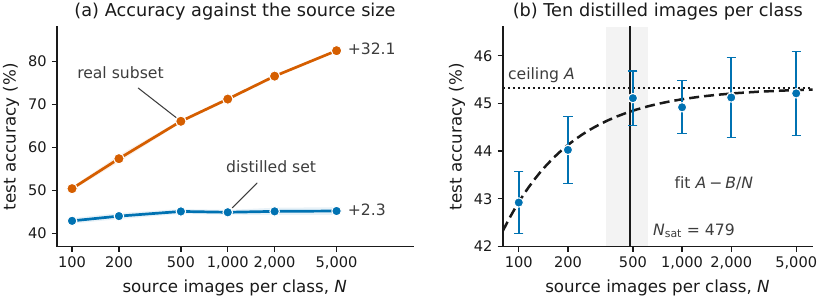}
\caption{\textbf{Accuracy against the source size on CIFAR-10.} (a) Accuracy against the number of source images per class, for a ConvNet trained directly on a class-balanced random subset of $N$ real images per class (orange) and for the same ConvNet trained on ten images per class distilled from that subset with distribution matching (blue). The numbers at the right give the gain from 100 to 5{,}000 source images per class. (b) The distilled set on an enlarged scale, with the fit $A - B/N$ and its ceiling. The vertical line marks the saturation point, where the fit lies 0.5 points below the ceiling, and the band is its 95\% interval. Bands in (a) and error bars in (b) show the standard deviation over the runs of each configuration.}
\label{fig:teaser}
\end{figure}

Figure~\ref{fig:teaser} illustrates this redundancy for distribution matching \citep{zhao2023dm} on CIFAR-10, where a network trained directly on a class-balanced random subset improves its accuracy from 50.4\% to 82.5\% as the subset grows from 100 to 5{,}000 images per class. When the network is trained on ten images per class distilled from such subsets, its test accuracy rises only from 42.9\% to about 45\% and then levels off. We call the source size at which the fitted accuracy comes within 0.5 points of its ceiling the \textbf{\emph{saturation point}}, and for this synthetic set it is 479 source images per class, 10\% of CIFAR-10.

Figure~\ref{fig:teaser} raises the question of how variation in the source subset carries over to the distilled set. DM matches the mean features of the synthetic images to those of the source images within each class. To first order in $1/N$, the expected squared discrepancy is the sum of an approximation error, the smallest value that $n$ synthetic images can reach, and a sampling term $c_n/N$, in which the sampling error reaches the distilled set along the directions in which the embedding of the synthetic images can move, weighted by the curvature of the set of reachable embeddings. The number of such directions is at most $nd$ for images with $d$ pixels, which on CIFAR-10 already admits almost all of the feature variance at one image per class. Measured on CIFAR-10, the sampling term of the distilled set is as large as the sampling error of its source at every IPC (Figure~\ref{fig:inheritance}a), and it falls below the fitted floor of the discrepancy of ten images per class at a few hundred source images per class (Figure~\ref{fig:mechanism}b).

The theory first expands the expected squared discrepancy to first order in $1/N$ for the kernel behind the maximum mean discrepancy \citep{gretton2012mmd} view of distribution matching \citep{zhao2023dm} (Theorem~\ref{thm:coef}). The \textbf{\emph{sampling coefficient}} is $c_n = \operatorname{tr}((I+S)^{-1}\Pi\Sigma\Pi)$, the feature covariance $\Sigma$ on the tangent space of the reachable embeddings, reweighted by their curvature. Theorem~\ref{thm:pca} then evaluates the coefficient in closed form for second-moment matching, where distribution matching reduces to a principal component analysis of the source sample.

For the kernel of DM on images, Theorem~\ref{thm:coef} leaves $c_n$ to measurement, and in our main CIFAR-10 configuration $c_n/\sigma^2$ lies between 0.92 and 0.98 for every IPC from 1 to 50, as for the source sample itself. Even a single synthetic image per class thus carries almost all of the sampling error of its source, and the coefficient does not grow with the IPC. A coefficient close to $\sigma^2$ can arise from a tangent space that carries all of the feature variance or from a smaller share that curvature amplifies, and the spread of the distilled sets across source subsets separates the two. With five or more synthetic images per class in our CIFAR-10 experiments, the distilled embedding shifts, on average, by nearly the same amount as the source embedding along the direction of the source shift. In the nearest-point model of the theory, this indicates that the tangent space captures most of the source variation. For second-moment matching on CIFAR-10 features, in contrast, curvature amplifies a smaller tangential component and yields a similarly large sampling coefficient. From five images per class on, what grows with the IPC is the fitted accuracy cost of a given discrepancy.

The contributions are summarized as follows.
\begin{itemize}[leftmargin=*,itemsep=2pt]
\item We derive a first-order expansion in $1/N$ for the expected squared kernel discrepancy of a distribution-matching synthetic set, characterize the sampling coefficient through the tangent space and the curvature of the set of reachable embeddings, bound it by the spectrum of the feature covariance, and compute it in closed form for second-moment matching.
\item We measure the sampling coefficient on CIFAR-10 and in controlled experiments. In our main CIFAR-10 configuration, it stays at 0.92 to 0.98 of the feature variance from 1 to 50 images per class while the fitted floor of the discrepancy falls by a factor of nearly 300. The closed form of the solvable case agrees with simulation on Gaussian data to within $0.01\,\sigma^2$ and with measurements on CIFAR-10 features to within $0.03\,\sigma^2$.
\item We relate the sampling term to accuracy through a fitted accuracy cost, as an empirical model, and give the source size at which the fitted accuracy comes within 0.5 points of its ceiling, for the group normalization of our main grid and for the official DM configuration. At three held-out source sizes, the fitted curves predict mean accuracy with a mean absolute error of 0.15 points.
\end{itemize}

\section{Related Work}

\paragraph{Dataset distillation.} The main families of methods are covered in the surveys by \citet{sachdeva2023survey} and \citet{lei2024survey}. Further methods generate the distilled set with adversarial or diffusion models, refine parameter matching, or address fine-grained classes, pre-trained encoders and medical images \citep{li2020soft,li2022compressed,li2024importance,li2024pruning,li2024generative,su2024diffusion,zou2025vlcp,ye2025igds,cai2026evlf,ma2026fd2,peng2026clp}. Theoretical work has so far concentrated on how large a distilled set must be. \citet{izzo2023theoretical}, \citet{maalouf2023size} and \citet{chen2024krr} bound the size of a distilled set for ridge and kernel ridge regression, \citet{utilityboundary2025} derive scaling laws in the synthetic set size, \citet{rateutility2025} measure the storage cost of synthetic sets in bits, and \citet{li2026composition} analyze how separately distilled sets combine. These analyses take the complete source set as given. \citet{dey2026softlabels} show that with soft labels and knowledge distillation, accuracy is governed mainly by training compute and depends little on the size or quality of the training subset, and \citet{li2026ddranking} separate the contribution of soft labels in evaluation. We study hard-label distribution matching, where the synthetic images carry all of the information. Its variants align the features of several layers or attention maps, enrich the sampled networks, match higher moments or characteristic functions, or measure the discrepancy in hyperbolic space \citep{wang2022cafe,sajedi2023datadam,zhao2023idm,zhang2024m3d,wang2025ncfm,li2025hyperbolic}.

\paragraph{Redundancy of the source set.} \citet{xu2024gold} measure the maximum pruning ratio, the largest fraction of the source data that can be removed at random while the accuracy of distillation is maintained, for six methods on four datasets, and propose loss-based and causal criteria for pruning it. \citet{moser2024distill} prune the source set by loss value before distillation. These studies quantify how much source data can be removed and how to select it. For distribution matching, we derive the leading contribution of source sampling to the expected squared kernel discrepancy, with a coefficient determined by the geometry of the reachable embeddings, and relate it empirically to test accuracy across synthetic set sizes.

\paragraph{Kernel mean embeddings.} Kernel herding constructs a small set of points whose mean embedding matches that of a distribution \citep{chen2010herding}, and kernel quadrature relates the achievable approximation error to the kernel spectrum \citep{bach2017quadrature}. Distribution matching is an instance of this problem with free synthetic images \citep{muandet2017kme}. Our analysis adds that the target distribution is known only through a finite sample, whose mean embedding converges at the rate $N^{-1/2}$ \citep{tolstikhin2017minimax}.

\paragraph{Spectral learning curves.} The learning curves of kernel regression are determined by the eigenvalue spectrum of the kernel \citep{caponnetto2007optimal,bordelon2020spectrum}. Theorem~\ref{thm:coef} is an analogue for distillation, in which the relevant quantity is the fraction of the spectrum that the synthetic set can follow. The closed form of Theorem~\ref{thm:pca} is related to the asymptotic theory of sample principal components \citep{anderson1963asymptotic}.

\section{Problem Setup}
\label{sec:setup}

\paragraph{Two axes.} Let $\mathcal{D}$ be a labeled dataset with $C$ classes, from which we draw, for a number $N$ of source images per class, a class-balanced subset $\mathcal{D}_N$ uniformly at random. A distillation algorithm maps $\mathcal{D}_N$ to a synthetic set $\mathcal{S}_N$ with $n$ images per class, where $n$ is the IPC. We evaluate $\mathcal{S}_N$ in the standard way, by training a network from scratch on it and reporting test accuracy. In the main CIFAR-10 grid, each configuration below $N = 5{,}000$ is run on at least three source subsets with three distillation seeds per subset, and every synthetic set is evaluated with three evaluation seeds. The distillation seeds do not depend on the subset, so seeds and subsets are crossed. At $N = 5{,}000$, the subset is the whole training set, and nine distillation seeds are used. We write $\acc(n,N)$ for the mean over the distillation runs of a configuration, each averaged over its evaluation seeds, and report standard deviations over the same runs.

\paragraph{Saturation point.} For each IPC we summarize the dependence on $N$ by fitting
\begin{equation}
\acc(n,N) = A_n - \frac{B_n}{N}.
\label{eq:fit}
\end{equation}
The ceiling $A_n$ is the accuracy with unlimited source data, and the sensitivity $B_n$ measures how strongly the distilled set depends on the source size. The saturation point at tolerance $\tau$ is $\Nsat(n) = B_n/\tau$, the source size at which the remaining gap to the ceiling equals $\tau$. We use $\tau = 0.5$ percentage points throughout and report the fit and the saturation point for every IPC. Section~\ref{sec:accuracy} motivates this fit under a local assumption that relates test accuracy to the excess squared discrepancy.

\paragraph{Distribution matching.} Distribution matching (DM) \citep{zhao2023dm} learns the synthetic images of each class separately, and at every iteration it samples a randomly initialized network $\psi_\theta$ and a random augmentation, draws a minibatch of real images of the class, and decreases the squared distance between the mean network features of the real minibatch and those of the synthetic images. \citet{zhao2023dm} describe this objective as a maximum mean discrepancy. The following lemma writes out the corresponding kernel, which the analysis below uses. All proofs are in Appendix~\ref{app:proofs}.

\begin{lemma}[DM minimizes a kernel discrepancy]
\label{lem:dm}
Let $\theta$ be drawn from a distribution over networks with features $\psi_\theta(x)\in\mathbb{R}^p$, and define the kernel $k(x,x') = \E_\theta[\psi_\theta(x)^\top \psi_\theta(x')]$. For finite sets $D$ and $S$ with empirical distributions $P_D$ and $P_S$,
\begin{equation}
\E_\theta \Big\| \frac{1}{|D|}\sum_{x\in D}\psi_\theta(x) - \frac{1}{|S|}\sum_{s\in S}\psi_\theta(s) \Big\|^2 = \MMD_k^2(P_D, P_S).
\end{equation}
The identity also holds when the same random augmentation is applied to both sets, with the expectation taken over the augmentation as well. Replacing $D$ by a uniformly drawn minibatch leaves the gradient with respect to $S$ unbiased.
\end{lemma}

By the last statement of the lemma, the size of the real minibatch changes the noise of the optimization but not the objective (Appendix~\ref{sec:batch}).

\section{Theory}
\label{sec:theory}

We analyze one class at a time and first consider $N$ independent draws from the distribution $P$ of its images, with empirical distribution $P_N$. The corresponding sampling term for the fixed pool that the experiments sample without replacement follows Theorem~\ref{thm:coef}. The kernel $k$ of Lemma~\ref{lem:dm} is bounded by $K = \sup_x k(x,x)$, is differentiable, and has reproducing kernel Hilbert space $\Hk$. The mean embedding of a distribution $Q$ is $\mu_Q = \E_{x\sim Q}[k(x,\cdot)] \in \Hk$, and $\MMD(Q,Q') = \|\mu_Q - \mu_{Q'}\|_{\Hk}$. For a synthetic set $S$ we write $\mu_S$ for the mean embedding of its empirical distribution.

The spread of the features is described by the covariance operator $\Sigma = \E_{x\sim P}[(k(x,\cdot)-\mu_P)\otimes(k(x,\cdot)-\mu_P)]$, whose eigenvalues $\lambda_1 \ge \lambda_2 \ge \cdots$ are the variances of the principal components and whose trace $\sigma^2 = \sum_l \lambda_l = \E\, k(x,x) - \E\, k(x,x')$, with $x$ and $x'$ drawn independently from $P$, is the total feature variance. The fraction of variance in the leading $m$ components is
\begin{equation}
\rho(m) = \frac{1}{\sigma^2}\sum_{l\le m}\lambda_l.
\end{equation}
The quantity $\mathcal{E}_n = \inf_{|S| = n}\MMD(P_S, P)$ is the smallest discrepancy that $n$ synthetic images can reach with unlimited source data, and we call $\mathcal{E}_n^2$ the approximation error.

\subsection{Effect of the Source Sample}

\begin{theorem}
\label{thm:oracle}
Let $S_N$ be a set of $n$ images with $\MMD(P_{S_N}, P_N) \le \inf_{|S|=n}\MMD(P_S, P_N) + \varepsilon$ for some $\varepsilon \ge 0$. Then
\begin{equation}
\mathcal{E}_n \;\le\; \MMD(P_{S_N}, P) \;\le\; \mathcal{E}_n + 2\,\MMD(P_N, P) + \varepsilon,
\end{equation}
and the distance between the source sample and the population satisfies $\E\,\MMD^2(P_N, P) = \sigma^2/N$. Consequently $\E\,\MMD(P_{S_N},P) \le \mathcal{E}_n + 2\sigma/\sqrt{N} + \varepsilon$ for every $n$.
\end{theorem}

A distilled set computed from $N$ source images is therefore worse than the best distilled set for the population by at most twice the distance between the sample and the population. This distance shrinks as $1/\sqrt{N}$ and does not depend on the IPC. The optimization error $\varepsilon$ enters additively.

\subsection{The Sampling Coefficient}

Theorem~\ref{thm:oracle} bounds the population MMD of an approximate minimizer of the empirical MMD. We now consider an exact empirical minimizer and derive the leading contribution of source sampling to its expected squared population MMD. Let $\mathcal{M}_n = \{\mu_S : |S| = n\}$ be the set of embeddings that $n$ images can reach, and let $G$ map a target embedding $\nu$ to a nearest point of $\mathcal{M}_n$, the embedding of a set $S(\nu) \in \arg\min_{|S|=n}\|\mu_S - \nu\|_{\Hk}$. The distilled set of the population has embedding $\mu^\circ = G(\mu_P)$ and residual $r^\circ = \mu^\circ - \mu_P$ with $\|r^\circ\| = \mathcal{E}_n$. The exact distilled set of the sample is $S_N = S(\mu_{P_N})$, and the sampling error $h = \mu_{P_N} - \mu_P$ of the source embedding is the average of $N$ independent copies of the centered feature $Z = k(x,\cdot) - \mu_P$.

\begin{tcolorbox}[enhanced,breakable=false,colback=boxback,colframe=boxframe,boxrule=0.4pt,arc=0pt,left=6pt,right=6pt,top=4pt,bottom=4pt,title={Regularity condition},coltitle=black,colbacktitle=boxframe!30,fonttitle=\small\scshape]
\begin{enumerate}[label=(R),leftmargin=2.2em,itemsep=2pt,topsep=0pt]
\item Near $\mu^\circ$ the set $\mathcal{M}_n$ is a three times continuously differentiable embedded submanifold of $\Hk$ of finite dimension, with tangent space $T$ at $\mu^\circ$, orthogonal projection $\Pi$ onto $T$ and second fundamental form $\mathrm{II}$. The point $\mu^\circ$ is the unique nearest point of $\mathcal{M}_n$ to $\mu_P$, and nearest points of targets that converge to $\mu_P$ converge to $\mu^\circ$. The symmetric operator $S$ on $T$ defined by $\langle St, t\rangle = \langle r^\circ, \mathrm{II}(t,t)\rangle$ satisfies $I + S \succ 0$.
\end{enumerate}
\end{tcolorbox}

The operator $S$ is the shape operator of $\mathcal{M}_n$ in the direction of the residual, scaled by the residual norm $\mathcal{E}_n$. It vanishes when the reachable set is flat near $\mu^\circ$ and when $\mathcal{E}_n = 0$. Optimality of $\mu^\circ$ gives $I + S \succeq 0$, and (R) asks for strictness. The convergence of nearest points holds whenever $\mathcal{M}_n$ is compact, as for a continuous kernel on a compact image domain, and whenever the feature space has finite dimension and $\mathcal{M}_n$ is closed.

\begin{lemma}[Perturbation identity]
\label{lem:perturb}
Under (R), as $h \to 0$ every nearest point $G(\mu_P + h)$ satisfies
\begin{equation}
\|G(\mu_P + h) - \mu_P\|^2 = \mathcal{E}_n^2 + \big\langle \Pi h, (I+S)^{-1}\Pi h\big\rangle + O(\|h\|^3).
\end{equation}
\end{lemma}

The identity is deterministic and holds regardless of the origin of the error, of which only the part tangent to the reachable set enters, reweighted by the curvature of the set.

\begin{theorem}[Sampling coefficient]
\label{thm:coef}
Assume (R) and $\E\,k(x,x)^2 < \infty$, which holds for a bounded kernel. For fixed $n$ and $N \to \infty$,
\begin{equation}
\E\,\MMD^2(P_{S_N}, P) = \mathcal{E}_n^2 + \frac{c_n}{N} + o\!\left(\frac{1}{N}\right), \qquad c_n = \operatorname{tr}\!\big((I+S)^{-1}\Pi\Sigma\Pi\big).
\label{eq:expansion}
\end{equation}
If $\gamma_{\min}$ and $\gamma_{\max}$ are the extreme eigenvalues of $(I+S)^{-1}$, then
\begin{equation}
\gamma_{\min}\,\sigma^2\phi_n \le c_n \le \gamma_{\max}\,\sigma^2\phi_n, \qquad \phi_n = \frac{\operatorname{tr}(\Pi\Sigma\Pi)}{\sigma^2} \le \rho(nd),
\label{eq:bound}
\end{equation}
where $d$ is the number of pixels of an image. In the flat case $S = 0$, $c_n = \sigma^2\phi_n$.
\end{theorem}

\begin{figure}[t]
\centering
\includegraphics[width=\linewidth]{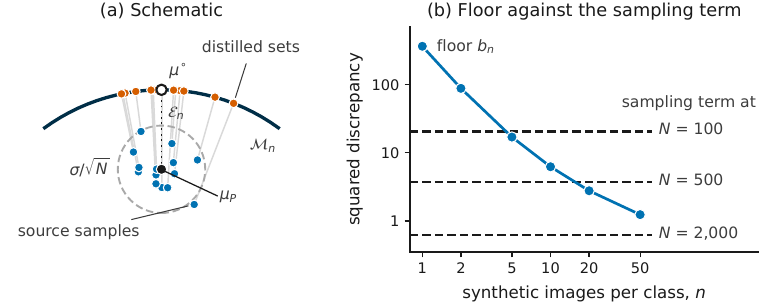}
\caption{\textbf{Geometry of the sampling term.} (a) The set $\mathcal{M}_n$ of reachable embeddings lies at distance $\mathcal{E}_n$ from the population embedding $\mu_P$. The embedding of every source sample (blue) is mapped to its nearest point of $\mathcal{M}_n$, the embedding of its distilled set (orange), so the sampling error reaches the distilled set along $\mathcal{M}_n$, enlarged where the set bends around the target. (b) Floor $b_n$ of the discrepancy on CIFAR-10 against the sampling term $\sigma^2(1/N - 1/5000)$ for three source sizes (dashed). The floor dominates where the dashed line lies below the solid one.}
\label{fig:mechanism}
\end{figure}

The sampling coefficient is the feature covariance restricted to the tangent directions of the reachable set and reweighted by its curvature. In the flat case, the full sampling error of the source sample, $\E\|h\|^2 = \sigma^2/N$ (Theorem~\ref{thm:oracle}), reaches the distilled set in the fraction $\phi_n$. Where the reachable set bends around the target, $S$ has negative eigenvalues and the sampling error along these directions is amplified, and where it bends away, the error is attenuated (Figure~\ref{fig:mechanism}a). In terms of the derivative $J = (I+S)^{-1}\Pi$ of the distillation map, $c_n = \operatorname{tr}(J\Sigma J^\ast) + \operatorname{tr}(SJ\Sigma J^\ast)$, a linear response and a curvature term. For a subset of $N$ images drawn without replacement from a pool of $M$ images, with the pool as the target and $\Sigma$ its covariance, the covariance of the sampling error is $\Sigma\,(1/N - 1/M)\,M/(M-1)$, and the leading term becomes $c_n(1/N - 1/M)\,M/(M-1)$.

\begin{corollary}[Linear response and tangent share]
\label{cor:share}
Under the conditions of Theorem~\ref{thm:coef}, the embedding of the distilled set has variance $\E\|\mu_{S_N} - \E\,\mu_{S_N}\|^2 = t_n/N + o(1/N)$ with $t_n = \operatorname{tr}(J\Sigma J^\ast)$, and if $\sigma^2 > 0$ and $t_n > 0$, the tangent share satisfies $\phi_n \ge c_n^2/(\sigma^2 t_n)$.
\end{corollary}

Both $c_n$ and $t_n$ can be measured from distilled sets, the first from their distance to the population and the second from their spread across source samples. The corollary therefore bounds the tangent share without access to $\Pi$ or $S$, and the curvature term is the difference $c_n - t_n$.

For images, however, the bound $\phi_n \le \rho(nd)$ is weak, since on CIFAR-10 $d = 3072$ and the kernel of distribution matching has $\rho(3072) = 0.997$, which allows one image per class to follow almost all of the feature variance. Section~\ref{sec:inherit} therefore measures $c_n$ and $t_n$.

\subsection{A Solvable Case: Second-Moment Matching}
\label{sec:pca}

The sampling coefficient has a closed form when the kernel is quadratic, which makes filtering and amplification of the sampling noise explicit. Let $x \in \mathbb{R}^d$ have mean zero and second moment $C = \sum_l \omega_l u_l u_l^\top$ with $\omega_1 \ge \omega_2 \ge \cdots \ge \omega_d$, and let $k(x,x') = \langle x, x'\rangle^2$. The feature of $x$ is the matrix $xx^\top$, the embedding of a set $S$ is its second moment $C_S = \frac{1}{n}\sum_{s \in S} ss^\top$, and $\MMD^2(P_S, P) = \|C_S - C\|_F^2$. This kernel is unbounded, and a moment condition takes the place of the bound $K$. We write $\widehat C_N$ for the second moment of the source sample and $T_n$ for the truncation of a symmetric matrix to its $n$ leading eigenpairs.

\begin{theorem}[Second-moment matching]
\label{thm:pca}
Let $x$ have a finite eighth moment and let $n \le d$.
\begin{enumerate}[label=(\roman*),leftmargin=2.2em,itemsep=2pt,topsep=2pt]
\item Distribution matching returns the truncation of the sample second moment, $C_{S_N} = T_n(\widehat C_N)$, attained by the points $s_l = \sqrt{n\hat\omega_l}\,\hat u_l$ built from the eigenpairs $(\hat\omega_l, \hat u_l)$ of $\widehat C_N$.
\item The approximation error is $\mathcal{E}_n^2 = \sum_{j>n}\omega_j^2$.
\item If $n = d$, then $c_n = \sigma^2$. If $n < d$ and $\omega_n > \omega_{n+1}$, then (R) holds and
\begin{equation}
c_n = \sum_{i,j\le n} v_{ij} + 2\sum_{i\le n<j} v_{ij}\,\frac{\omega_i}{\omega_i - \omega_j}, \qquad v_{ij} = \operatorname{Var}\big(\langle u_i, x\rangle\langle u_j, x\rangle\big),
\label{eq:pca}
\end{equation}
while $\sigma^2 = \sum_{i,j} v_{ij}$. For Gaussian data $v_{ij} = \omega_i\omega_j$ for $i \ne j$ and $v_{ii} = 2\omega_i^2$.
\end{enumerate}
\end{theorem}

Distribution matching with the quadratic kernel is therefore a principal component analysis of the source sample, and the difference between the sampling coefficient and the full feature variance separates into two terms,
\begin{equation}
c_n - \sigma^2 = \underbrace{2\sum_{i\le n<j} v_{ij}\,\frac{\omega_j}{\omega_i - \omega_j}}_{\text{amplification}} \;-\; \underbrace{\sum_{i,j>n} v_{ij}}_{\text{filtering}}.
\label{eq:decomp}
\end{equation}
A small synthetic set filters the sampling noise of the directions that it cannot represent, and it amplifies the noise that rotates the directions that it keeps, by a factor that diverges as the gap between $\omega_n$ and $\omega_{n+1}$ closes. Either term can dominate. For the Gaussian power-law spectra of Section~\ref{sec:controlled}, filtering dominates for small $n$ when the spectrum decays slowly, so that $c_n$ grows with $n$, and a single synthetic point already carries almost all of $\sigma^2$ when it decays fast. Section~\ref{sec:controlled} compares \eqref{eq:pca} with simulation.

\subsection{Consequences for Accuracy}
\label{sec:accuracy}

Let $a(S)$ denote the expected test accuracy of a classifier trained on the synthetic set $S$, where the expectation is taken over the randomness of the training. When $S_N$ is distilled from a random source sample, we take a further expectation over that sample. For several classes, the quantities $\mathcal{E}_n^2$ and $c_n$ are summed over the classes.

\begin{tcolorbox}[enhanced,breakable=false,colback=boxback,colframe=boxframe,boxrule=0.4pt,arc=0pt,left=6pt,right=6pt,top=4pt,bottom=4pt,title={Assumption on accuracy},coltitle=black,colbacktitle=boxframe!30,fonttitle=\small\scshape]
\begin{enumerate}[label=(A),leftmargin=2.2em,itemsep=2pt,topsep=0pt]
\item The accuracy $a(S)$ is bounded, and near the population solution it has the expansion $a(S) = a_n - s_n\Delta + o(\Delta)$, where $\Delta = \MMD^2(P_S,P) - \mathcal{E}_n^2$ is the excess squared discrepancy and $s_n > 0$.
\end{enumerate}
\end{tcolorbox}

\begin{corollary}
\label{cor:accuracy}
Under the conditions of Theorem~\ref{thm:coef} and (A), for fixed $n$ and $N \to \infty$,
\begin{equation}
\E\,a(S_N) = a_n - \frac{B_n}{N} + o\!\left(\frac{1}{N}\right), \qquad B_n = s_n c_n, \qquad \Nsat(n) = \frac{s_n c_n}{\tau}.
\end{equation}
\end{corollary}

The $1/N$ form itself holds for any smooth response, since a formal second-order expansion of an expected accuracy that is a twice-differentiable function $f$ of the source embedding gives the term $\frac{1}{2N}\operatorname{tr}\big(D^2f(\mu_P)\,\Sigma\big)$. Assumption (A) is what lets this coefficient factor as $s_n c_n$. It is an empirical model of how accuracy responds to the discrepancy, separate from the geometry of (R), and Section~\ref{sec:closure} estimates $s_n$ from data.

The corollary motivates the fitted form \eqref{eq:fit}, whose intercept $A_n$ estimates $a_n$, and separates its sensitivity into the sampling coefficient $c_n$ and the accuracy cost $s_n$ of a unit of discrepancy. A second scale does not involve accuracy, namely the source size $N^\ast(n) = c_n/\mathcal{E}_n^2$ at which the sampling term equals the approximation error, beyond which the approximation error dominates the discrepancy. At $N^\ast$ the remaining accuracy gap to $a_n$ is $s_n c_n/N^\ast = s_n\mathcal{E}_n^2$, so under the first-order model the two scales coincide when $s_n\mathcal{E}_n^2 = \tau$.

\section{Experiments}

\subsection{Setup}
\label{sec:expsetup}

We use CIFAR-10 \citep{krizhevsky2009cifar} with source sizes $N \in \{100, 200, 500, 1000, 2000, 5000\}$ images per class and IPC $n \in \{1, 2, 5, 10, 20, 50\}$, with six subsets per source size for IPC 5 and 10. DM runs for 20{,}000 iterations with a real minibatch of 256 images per class and differentiable Siamese augmentation \citep{zhao2021dsa}. The distillation and evaluation network of the main grid is the three-block ConvNet of the DM code base with group normalization in four groups, whereas the official code normalizes each channel separately. Relative to the official normalization, this choice lowers the accuracy from the full source set by 4.1 and 4.7 points at IPC 10 and 50. Section~\ref{sec:official} repeats the experiment with the official normalization, which reproduces the published accuracies. Evaluation trains the ConvNet for 1{,}000 epochs with the same augmentation.

The measured coefficient is compared with two reference points throughout this section. If each synthetic image followed one principal component, the tangent share would be $\rho(n)$, whereas a parameter-counting heuristic lets the coefficient of $1/N$ grow in proportion to the $nd$ pixel values of the synthetic set \citep{vandervaart1998asymptotic}.

\subsection{Accuracy Against the Source Size}
\label{sec:ipc}

With group normalization, increasing the synthetic set from 10 to 50 images per class raises the saturation point, at which the fitted accuracy lies 0.5 points below its ceiling, from 479 to 1{,}253 source images per class, 10\% and 25\% of the class (Tables~\ref{tab:grid} and~\ref{tab:fits}). The saturation point thus grows by a factor of 2.6, less than the factor of 5 of parameter counting, and it changes little when the real minibatch is reduced from 256 to 64 images (Appendix~\ref{sec:batch}). Below ten images per class, the saturation point lies between 172 and 498 source images per class without a clear order, and its intervals are wide and include zero at IPC 2. At 300, 750 and 3{,}000 source images per class, which the fits do not use, the fitted curves of IPC 10 and 50 predict the mean accuracy of the six held-out configurations with a mean absolute error of 0.15 points and a maximum of 0.32, and their squared discrepancy to within 0.12 (Table~\ref{tab:heldout}). Appendices~\ref{app:details} to~\ref{app:variance} give all settings, distilled images and fitted parameters, and Appendices~\ref{app:cifar100} and~\ref{app:pathmnist} report CIFAR-100 and PathMNIST.

\begin{table}[t]
\centering
\caption{\textbf{Test accuracy (\%) on CIFAR-10 for every configuration of the main grid.} Mean and standard deviation over the runs of each configuration. The last row reports the test accuracy of networks trained directly on the source subsets.}
\label{tab:grid}
\small
\begin{tabular}{lcccccc}
\toprule
 & \multicolumn{6}{c}{Source images per class} \\
 & 100 & 200 & 500 & 1{,}000 & 2{,}000 & 5{,}000 \\
\midrule
IPC 1 & 28.41 $\pm$ 0.74 & 29.74 $\pm$ 0.95 & 29.90 $\pm$ 0.36 & 30.64 $\pm$ 0.64 & 30.81 $\pm$ 0.41 & 30.99 $\pm$ 0.69 \\
IPC 2 & 30.38 $\pm$ 1.50 & 32.29 $\pm$ 1.32 & 31.68 $\pm$ 1.42 & 32.14 $\pm$ 0.85 & 31.96 $\pm$ 1.07 & 32.19 $\pm$ 1.30 \\
IPC 5 & 36.79 $\pm$ 0.90 & 36.72 $\pm$ 1.02 & 37.35 $\pm$ 0.84 & 37.59 $\pm$ 0.92 & 37.56 $\pm$ 0.85 & 37.24 $\pm$ 0.97 \\
IPC 10 & 42.92 $\pm$ 0.64 & 44.02 $\pm$ 0.70 & 45.11 $\pm$ 0.57 & 44.91 $\pm$ 0.55 & 45.12 $\pm$ 0.84 & 45.21 $\pm$ 0.89 \\
IPC 20 & 47.93 $\pm$ 0.60 & 49.95 $\pm$ 0.99 & 51.43 $\pm$ 0.51 & 51.97 $\pm$ 0.59 & 51.86 $\pm$ 0.53 & 52.02 $\pm$ 0.88 \\
IPC 50 & 52.04 $\pm$ 0.39 & 54.96 $\pm$ 0.89 & 57.13 $\pm$ 0.36 & 57.62 $\pm$ 0.42 & 58.15 $\pm$ 0.56 & 57.96 $\pm$ 0.70 \\
\midrule
Real subset & 50.41 $\pm$ 0.37 & 57.37 $\pm$ 0.82 & 66.06 $\pm$ 0.32 & 71.22 $\pm$ 0.39 & 76.55 $\pm$ 0.29 & 82.47 $\pm$ 0.08 \\
\bottomrule
\end{tabular}
\end{table}

\begin{table}[t]
\centering
\caption{\textbf{Source images needed on CIFAR-10.} The ceiling is the fitted accuracy with unlimited source data. The saturation point, with its 95\% interval, is the number of source images per class at which the fit lies 0.5 points below the ceiling, also given as a share of the 5{,}000 images of a class and relative to the fitted accuracy at the full training set. The last column is the sampling coefficient relative to the total feature variance (Section~\ref{sec:inherit}), with its 95\% interval. The intervals treat runs as independent, and Appendix~\ref{app:variance} repeats the fits with subset means.}
\label{tab:fits}
\small
\begin{tabular}{rccccc}
\toprule
IPC & Ceiling $A_n$ (\%) & Saturation point $\Nsat$ & Share of the class & Relative to full set & $c_n/\sigma^2$ \\
\midrule
1 & 30.74 & 498 [220, 776] & 10\% & 453 & 0.92 $\pm$ 0.29 \\
2 & 32.23 & 286 [$-$29, 601] & 6\% & 271 & 0.95 $\pm$ 0.12 \\
5 & 37.52 & 172 [28, 315] & 3\% & 166 & 0.96 $\pm$ 0.07 \\
10 & 45.32 & 479 [342, 616] & 10\% & 437 & 0.96 $\pm$ 0.06 \\
20 & 52.23 & 859 [726, 993] & 17\% & 733 & 0.98 $\pm$ 0.04 \\
50 & 58.30 & 1{,}253 [1{,}160, 1{,}347] & 25\% & 1{,}002 & 0.96 $\pm$ 0.04 \\
\bottomrule
\end{tabular}
\end{table}

\subsection{The Official Normalization}
\label{sec:official}

With the per-channel normalization of the official DM code, the saturation point rises to 534 source images per class at IPC 10 and to 1{,}679 at IPC 50, and to 482 and 1{,}257 relative to the fitted accuracy at the full training set (Table~\ref{tab:officialmain}). At IPC 5 and 20, it is 428 and 1{,}020 (Appendix~\ref{app:norm}). These runs cover 20 to 5{,}000 source images per class, with three subsets and three distillation seeds at 100 to 2{,}000 source images per class and one subset elsewhere, and the fits use 100 to 5{,}000 images per class, as in the main grid. From the full source set, the distilled sets reach 49.3\% and 62.7\% against the published 48.9\% and 63.0\% \citep{zhao2023dm}.

\begin{table}[t]
\centering
\caption{\textbf{Official DM configuration with per-channel normalization on CIFAR-10.} Test accuracy (\%), averaged over three subsets and three distillation seeds at 100 to 2{,}000 source images per class, and over three seeds on one subset elsewhere. Saturation point from the fit over 100 to 5{,}000 images per class. IPC 50 requires at least 50 source images per class.}
\label{tab:officialmain}
\small
\begin{tabular}{rccccccccc}
\toprule
 & \multicolumn{8}{c}{Source images per class} & \\
IPC & 20 & 50 & 100 & 200 & 500 & 1{,}000 & 2{,}000 & 5{,}000 & Saturation point $\Nsat$ \\
\midrule
10 & 37.76 & 43.23 & 46.07 & 48.10 & 48.48 & 48.55 & 48.85 & 49.31 & 534 \\
50 & -- & 49.60 & 54.64 & 58.53 & 61.35 & 61.91 & 62.37 & 62.70 & 1{,}679 \\
\bottomrule
\end{tabular}
\end{table}

\begin{figure}[t]
\centering
\includegraphics[width=\linewidth]{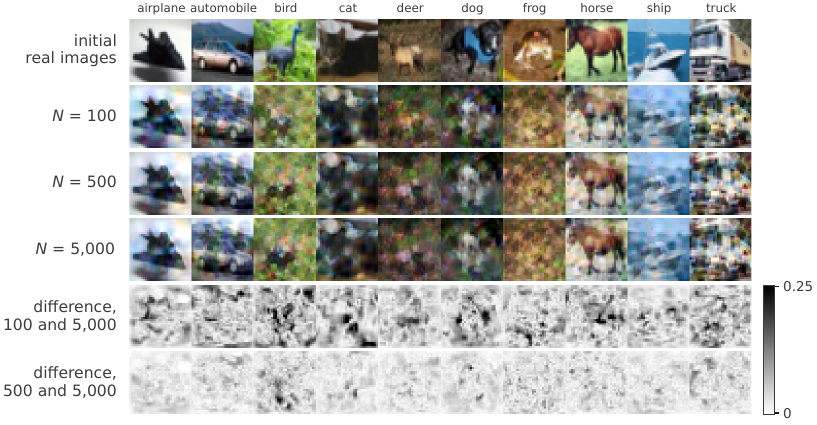}
\caption{\textbf{Distilled images from a common initialization.} Ten images per class are distilled on CIFAR-10 from the same initial real images and from 100, 500, or 5{,}000 source images per class, and the first image of each class is shown. The last two rows give the absolute pixel difference to the set distilled from 5{,}000 source images per class, averaged over the color channels, on the grayscale at the right for pixel values in $[0, 1]$. The mean absolute differences in the text are taken over all pixels of the 100 synthetic images.}
\label{fig:images}
\end{figure}

\subsection{The Sampling Coefficient on CIFAR-10}
\label{sec:inherit}

For every distilled set, we compute its squared discrepancy to all $M = 5{,}000$ training images of its class with ten fixed random networks and without augmentation, and fit $\E\,\MMD^2 = b_n + c_n(1/N - 1/M)$ for each IPC. Repeating the measurement with the augmentation of training changes $c_n/\sigma^2$ by less than 0.04 at IPC 1, 10 and 50, and using 40 random networks instead of ten changes it by at most 0.007 (Appendix~\ref{app:kernel}). The coefficient $c_n$ estimates the sampling coefficient of \eqref{eq:expansion}. The floor $b_n$ is the discrepancy that remains with the full training set as the target, and it estimates the approximation error $\mathcal{E}_n^2$ up to the optimization error and the difference between the training set and the population. The total feature variance, summed over the ten classes, is $\sigma^2 = 2{,}091$, and the same fit applied to the source subsets themselves gives $c/\sigma^2 = 0.989$.

\begin{figure}[t]
\centering
\includegraphics[width=\linewidth]{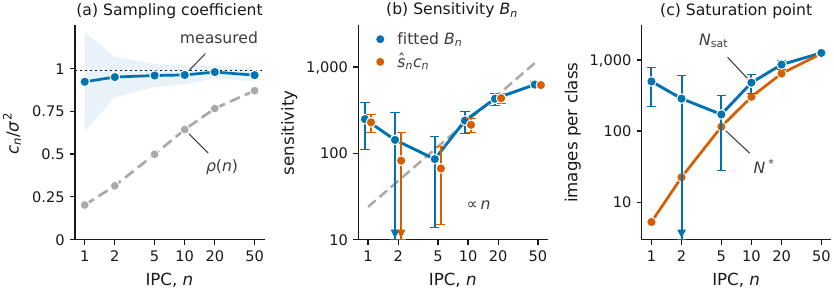}
\caption{\textbf{Sampling coefficient, sensitivity and saturation point on CIFAR-10.} (a) Measured sampling coefficient $c_n/\sigma^2$ (blue) against the fraction $\rho(n)$ (gray) expected if each synthetic image followed one principal component. The dotted line is the value for the source sample itself. (b) Fitted sensitivity $B_n$ and the product $\hat s_n c_n$ of the accuracy cost and the sampling coefficient, and a dashed line proportional to $n$ for parameter counting. At IPC 2, both intervals extend below the axis, as the arrows mark. (c) Saturation point $\Nsat$ from the accuracy fit (blue) and crossover $N^\ast$ of the two error terms (orange), where the interval at IPC 2 also extends below the axis. Bands and error bars show 95\% intervals.}
\label{fig:inheritance}
\end{figure}

The fitted floor $b_n$ falls from 363.8 at one image per class to 1.24 at fifty, by a factor of nearly 300. The ratio $c_n/\sigma^2$ lies between 0.92 and 0.98 at every IPC (Table~\ref{tab:fits} and Figure~\ref{fig:inheritance}a). If each synthetic image followed one principal component, the ratio would be $\rho(n)$, which rises from 0.20 at one image to 0.87 at fifty. The measured ratio is close to one at every IPC, a value that the bound \eqref{eq:bound}, with $\rho(nd) \ge \rho(3072) = 0.997$, permits. On CIFAR-10, the sampling coefficient therefore does not depend measurably on the IPC, and the dependence of the discrepancy on the IPC lies in the floor $b_n$.

Whether a distilled set moves with its own source subset is measured by pairing every distilled set with that subset. Let $h$ be the offset of the embedding of the subset from that of the full class, and $\delta$ the offset of the embedding of the distilled set from that of the sets distilled from the full class. The ratio $\sum\langle\delta, h\rangle/\sum\|h\|^2$, which equals $c_n/\sigma^2$ to first order in the nearest-point model of the theory, is 1.01, 1.00, 1.00 and 1.00 for 5, 10, 20 and 50 images per class, and close to zero when the sets are paired with a different subset (Table~\ref{tab:linear} and Figure~\ref{fig:paired}). On average, the embedding of a distilled set thus shifts by nearly the same amount along the direction in which the embedding of its source shifts. The response is not inherited from the initial images, which are drawn from the source subset. In a regression of $\delta$ on $h$ and on the offset of the initial images from their subset, the second coefficient is at most 0.03, and sets that share their initial images show the same dependence on the source size, with a squared discrepancy of 6.3, 9.8 and 23.8 at 5{,}000, 500 and 100 source images per class (Figure~\ref{fig:images}).

The spread of the distilled embeddings across source subsets gives the linear response $t_n$ of Corollary~\ref{cor:share}, with $t_n/\sigma^2$ of 1.07, 1.01, 1.00 and 0.99, so the curvature term $c_n - t_n$ is not distinguishable from zero (Appendix~\ref{app:linear}). Read in the nearest-point model, the estimates bound the tangent share from below by 0.86, 0.95, 0.96 and 0.92, and by 0.70, 0.78, 0.82 and 0.79 after allowing for the error of $c_n$ and $t_n$, so the sampling coefficient arises mainly from the tangential response.

Doubling the iterations of DM to 40{,}000 at IPC 10 lowers the discrepancy by the same amount, 0.42 to 0.46, at every source size from 200 to 5{,}000 images per class. The floor thus falls, while the sampling coefficient, the linear response and the accuracy keep their values (Appendix~\ref{sec:batch}). With the official normalization, the ratio is 0.93 and 0.89 at IPC 10 and 50, with a linear response of 0.95 and 0.94 and a paired ratio of 0.92 and 0.97 (Appendix~\ref{app:norm}). At the same two IPCs, the paired ratio is 1.00 and 1.00 on CIFAR-100 and 0.88 and 0.95 on PathMNIST (Appendices~\ref{app:cifar100} and~\ref{app:pathmnist}). With the training set of $M$ images per class as the pool, the two terms are equal at $N^\ast = (b_n/c_n + 1/M)^{-1}$ (Figure~\ref{fig:mechanism}b).

\subsection{From Discrepancy to Accuracy}
\label{sec:closure}

Across the main CIFAR-10 grid, the estimated sampling coefficient varies little with the IPC. The accuracy cost $\hat s_n$, the number of accuracy points lost per unit of squared discrepancy, estimated by regressing accuracy on the discrepancy across all runs of each IPC, rises in contrast from 0.033 at IPC 5 to 0.308 at IPC 50, a factor of nine (Table~\ref{tab:fitsfull}). Under assumption (A), the two quantities enter the sensitivity to the source size through $B_n = s_n c_n$ (Corollary~\ref{cor:accuracy}). Multiplied by the sampling coefficient, the cost reproduces the fitted sensitivity $B_n$ to within 11\% for 10, 20 and 50 images per class and to within 22\% at IPC 5 (Figure~\ref{fig:inheritance}b). Both quantities are fitted against $1/N$ on the same runs, so the agreement is a consistency check of Corollary~\ref{cor:accuracy} rather than an independent test of (A).

\subsection{Controlled Experiments}
\label{sec:controlled}

\begin{figure}[t]
\centering
\includegraphics[width=\linewidth]{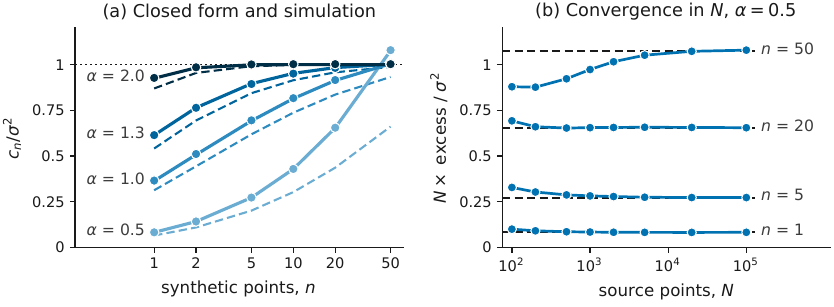}
\caption{\textbf{Second-moment matching on Gaussian data.} (a) Sampling coefficient against the number of synthetic points for four spectra $\omega_l = l^{-\alpha}$. Solid lines show the closed form of Theorem~\ref{thm:pca}, points show the simulation at $N = 100{,}000$, and dashed lines the flat-case value $\phi_n$. (b) $N$ times the excess discrepancy against the source size for $\alpha = 0.5$, with the closed form as dashed lines.}
\label{fig:solvable}
\end{figure}

\paragraph{The solvable case.} The first experiment tests Theorem~\ref{thm:pca} on Gaussian data in 256 dimensions with second-moment eigenvalues $\omega_l = l^{-\alpha}$ for $\alpha \in \{0.5, 1.0, 1.3, 1.6, 2.0, 3.0\}$. With the quadratic kernel, the distilled set is the truncation of the sample second moment, so no optimization is involved. For every spectrum, $n \in \{1, 2, 5, 10, 20, 50\}$ and eight source sizes from 100 to 100{,}000, we average the excess discrepancy over 2{,}000 source samples. At $N = 100{,}000$, the simulated coefficient agrees with the closed form to within $0.01\,\sigma^2$ in all 36 cells (Figure~\ref{fig:solvable}a). For $\alpha = 0.5$ the coefficient rises from $0.08\,\sigma^2$ at one point to $1.08\,\sigma^2$ at fifty, where the amplification term of \eqref{eq:decomp} outweighs the filtering term, and for $\alpha \ge 2$ it is at least $0.92\,\sigma^2$ at every $n$. The first-order term is already accurate at $N = 100$ for $\alpha \ge 1$ and is reached more slowly for $\alpha = 0.5$ (Figure~\ref{fig:solvable}b).

\paragraph{The solvable case on image features.} The same check on real data uses the embeddings of the CIFAR-10 training images under one random ConvNet, projected to 64 dimensions and centered within each class. Theorem~\ref{thm:pca} predicts the coefficient from the eigenvalues and the fourth moments of each class. For $n \in \{1, 2, 5, 10, 20\}$ and source sizes from 100 to 2{,}000, drawn without replacement from the 5{,}000 images of a class, the measured coefficient averaged over the ten classes is within $0.03\,\sigma^2$ of the prediction in all 25 cells (Table~\ref{tab:realpca}). With five synthetic points, the flat case predicts a coefficient of $0.751\,\sigma^2$ and the closed form with curvature $0.935\,\sigma^2$, close to the $0.938\,\sigma^2$ measured at 2{,}000 source images per class. A coefficient close to $\sigma^2$ thus arises here from a smaller tangent share that curvature amplifies, unlike for DM on the images themselves.

\paragraph{Random ReLU features.} A third experiment uses a kernel without a closed form, random two-layer ReLU features of Gaussian classes (Appendix~\ref{app:gauss}). The sampling coefficient changes by a factor of at most two between one and fifty synthetic points, against a factor of 50 under the parameter-counting heuristic, and at two points the fitted coefficients exceed the estimated flat-case bounds for all four spectra.

\section{Conclusion}

In our main CIFAR-10 experiments, larger distilled sets need more source data to approach their accuracy ceilings from 5 to 50 synthetic images per class, while the estimated sampling coefficient stays close to the total feature variance and the fitted accuracy cost of a unit of discrepancy rises ninefold. The fitted accuracy comes within 0.5 points of its ceiling at about 10\% of the training set for 10 synthetic images per class and at about 25\% for 50, and at 11\% and 34\% with the official normalization. The theory gives the sampling coefficient through a first-order expansion and a geometric characterization, and the measurements show that a smaller synthetic set does not reduce the sampling noise inherited from its source. For DM on images, the distilled embedding tracks the shift of its source subset, whereas for second-moment matching on CIFAR-10 features, curvature amplifies a smaller tangential component. Under assumption (A), the first-order model predicts a saturation point of $s_n c_n/\tau$ for a tolerated accuracy gap $\tau$, where the accuracy cost $s_n$ is empirical.

\paragraph{Limitations.} The expansion of Theorem~\ref{thm:coef} assumes local regularity of the reachable embeddings and an exact minimizer. Theorem~\ref{thm:pca} establishes the regularity for second-moment matching under an eigengap, and for DM on images the paired and response measurements test the predictions of the local model. The saturation points are specific to DM with hard labels and to the ConvNet used for distillation and evaluation.

\subsubsection*{Broader Impact Statement}

For practitioners who distill from an existing labeled dataset, the fitted curves give a way to estimate how many source images per class are needed to approach a given accuracy. Using fewer source images provides no privacy guarantee for the individuals represented in them, and the privacy of distilled sets is itself disputed \citep{dong2022privacy,carlini2022nofreelunch}.

\bibliography{refs}

@article{wang2018dataset,
  title={Dataset Distillation},
  author={Wang, Tongzhou and Zhu, Jun-Yan and Torralba, Antonio and Efros, Alexei A.},
  journal={arXiv preprint arXiv:1811.10959},
  year={2018}
}

@inproceedings{zhao2021dc,
  title={Dataset Condensation with Gradient Matching},
  author={Zhao, Bo and Mopuri, Konda Reddy and Bilen, Hakan},
  booktitle={International Conference on Learning Representations},
  year={2021}
}

@inproceedings{zhao2021dsa,
  title={Dataset Condensation with Differentiable Siamese Augmentation},
  author={Zhao, Bo and Bilen, Hakan},
  booktitle={International Conference on Machine Learning},
  year={2021}
}

@inproceedings{zhao2023dm,
  title={Dataset Condensation with Distribution Matching},
  author={Zhao, Bo and Bilen, Hakan},
  booktitle={IEEE/CVF Winter Conference on Applications of Computer Vision},
  year={2023}
}

@inproceedings{cazenavette2022mtt,
  title={Dataset Distillation by Matching Training Trajectories},
  author={Cazenavette, George and Wang, Tongzhou and Torralba, Antonio and Efros, Alexei A. and Zhu, Jun-Yan},
  booktitle={IEEE/CVF Conference on Computer Vision and Pattern Recognition},
  year={2022}
}

@inproceedings{nguyen2021kip,
  title={Dataset Meta-Learning from Kernel Ridge-Regression},
  author={Nguyen, Timothy and Chen, Zhourong and Lee, Jaehoon},
  booktitle={International Conference on Learning Representations},
  year={2021}
}

@inproceedings{yin2023sre2l,
  title={Squeeze, Recover and Relabel: Dataset Condensation at {ImageNet} Scale From A New Perspective},
  author={Yin, Zeyuan and Xing, Eric and Shen, Zhiqiang},
  booktitle={Advances in Neural Information Processing Systems},
  year={2023}
}

@inproceedings{maalouf2023size,
  title={On the Size and Approximation Error of Distilled Datasets},
  author={Maalouf, Alaa and Tukan, Murad and Loo, Noel and Hasani, Ramin and Lechner, Mathias and Rus, Daniela},
  booktitle={Advances in Neural Information Processing Systems},
  year={2023}
}

@inproceedings{utilityboundary2025,
  title={Utility Boundary of Dataset Distillation: Scaling and Coverage Laws},
  author={Luo, Zhengquan and Xu, Zhiqiang},
  booktitle={International Conference on Machine Learning},
  year={2026}
}

@inproceedings{rateutility2025,
  title={Dataset Distillation as Data Compression: A Rate-Utility Perspective},
  author={Bao, Youneng and Liu, Yiping and Chen, Zhuo and Liang, Yongsheng and Li, Mu and Ma, Kede},
  booktitle={IEEE/CVF International Conference on Computer Vision},
  pages={519--529},
  year={2025}
}

@inproceedings{dey2026softlabels,
  title={Rethinking Dataset Distillation: Hard Truths about Soft Labels},
  author={Dey, Priyam and Sahdev, Aditya and Bhati, Sunny and Mopuri, Konda Reddy and Babu, R. Venkatesh},
  booktitle={IEEE/CVF Conference on Computer Vision and Pattern Recognition},
  year={2026}
}

@article{sachdeva2023survey,
  title={Data Distillation: A Survey},
  author={Sachdeva, Noveen and McAuley, Julian},
  journal={Transactions on Machine Learning Research},
  year={2023}
}

@article{lei2024survey,
  title={A Comprehensive Survey of Dataset Distillation},
  author={Lei, Shiye and Tao, Dacheng},
  journal={IEEE Transactions on Pattern Analysis and Machine Intelligence},
  volume={46},
  number={1},
  pages={17--32},
  year={2024}
}

@article{gretton2012mmd,
  title={A Kernel Two-Sample Test},
  author={Gretton, Arthur and Borgwardt, Karsten M. and Rasch, Malte J. and Sch{\"o}lkopf, Bernhard and Smola, Alexander},
  journal={Journal of Machine Learning Research},
  volume={13},
  pages={723--773},
  year={2012}
}

@article{muandet2017kme,
  title={Kernel Mean Embedding of Distributions: A Review and Beyond},
  author={Muandet, Krikamol and Fukumizu, Kenji and Sriperumbudur, Bharath and Sch{\"o}lkopf, Bernhard},
  journal={Foundations and Trends in Machine Learning},
  volume={10},
  number={1--2},
  pages={1--141},
  year={2017}
}

@inproceedings{chen2010herding,
  title={Super-Samples from Kernel Herding},
  author={Chen, Yutian and Welling, Max and Smola, Alex},
  booktitle={Conference on Uncertainty in Artificial Intelligence},
  year={2010}
}

@article{bach2017quadrature,
  title={On the Equivalence between Kernel Quadrature Rules and Random Feature Expansions},
  author={Bach, Francis},
  journal={Journal of Machine Learning Research},
  volume={18},
  number={21},
  pages={1--38},
  year={2017}
}

@article{caponnetto2007optimal,
  title={Optimal Rates for the Regularized Least-Squares Algorithm},
  author={Caponnetto, Andrea and De Vito, Ernesto},
  journal={Foundations of Computational Mathematics},
  volume={7},
  number={3},
  pages={331--368},
  year={2007}
}

@inproceedings{bordelon2020spectrum,
  title={Spectrum Dependent Learning Curves in Kernel Regression and Wide Neural Networks},
  author={Bordelon, Blake and Canatar, Abdulkadir and Pehlevan, Cengiz},
  booktitle={International Conference on Machine Learning},
  year={2020}
}

@book{vandervaart1998asymptotic,
  title={Asymptotic Statistics},
  author={van der Vaart, A. W.},
  publisher={Cambridge University Press},
  year={1998}
}

@techreport{krizhevsky2009cifar,
  title={Learning Multiple Layers of Features from Tiny Images},
  author={Krizhevsky, Alex},
  institution={University of Toronto},
  year={2009}
}

@inproceedings{xu2024gold,
  title={Distill Gold from Massive Ores: Bi-Level Data Pruning Towards Efficient Dataset Distillation},
  author={Xu, Yue and Li, Yong-Lu and Cui, Kaitong and Wang, Ziyu and Lu, Cewu and Tai, Yu-Wing and Tang, Chi-Keung},
  booktitle={European Conference on Computer Vision},
  year={2024}
}

@inproceedings{moser2024distill,
  title={Distill the Best, Ignore the Rest: A Study in Latent Dataset Distillation on Core-Sets},
  author={Moser, Brian B. and Raue, Federico and Nauen, Tobias C. and Frolov, Stanislav and Dengel, Andreas},
  booktitle={International Joint Conference on Neural Networks},
  year={2025}
}

@article{fan1949theorem,
  title={On a Theorem of {W}eyl Concerning Eigenvalues of Linear Transformations {I}},
  author={Fan, Ky},
  journal={Proceedings of the National Academy of Sciences},
  volume={35},
  number={11},
  pages={652--655},
  year={1949}
}

@article{eckart1936approximation,
  title={The approximation of one matrix by another of lower rank},
  author={Eckart, Carl and Young, Gale},
  journal={Psychometrika},
  volume={1},
  number={3},
  pages={211--218},
  year={1936}
}

@article{helmke1995critical,
  title={Critical points of matrix least squares distance functions},
  author={Helmke, Uwe and Shayman, Mark A.},
  journal={Linear Algebra and its Applications},
  volume={215},
  pages={1--19},
  year={1995}
}

@article{anderson1963asymptotic,
  title={Asymptotic theory for principal component analysis},
  author={Anderson, T. W.},
  journal={The Annals of Mathematical Statistics},
  volume={34},
  number={1},
  pages={122--148},
  year={1963}
}

@article{yang2023medmnist,
  title={{MedMNIST} v2 - A large-scale lightweight benchmark for {2D} and {3D} biomedical image classification},
  author={Yang, Jiancheng and Shi, Rui and Wei, Donglai and Liu, Zequan and Zhao, Lin and Ke, Bilian and Pfister, Hanspeter and Ni, Bingbing},
  journal={Scientific Data},
  volume={10},
  number={1},
  pages={41},
  year={2023}
}

@inproceedings{li2025hyperbolic,
  title={Hyperbolic Dataset Distillation},
  author={Li, Wenyuan and Li, Guang and Maeda, Keisuke and Ogawa, Takahiro and Haseyama, Miki},
  booktitle={Advances in Neural Information Processing Systems},
  year={2025}
}

@article{li2022compressed,
  title={Compressed Gastric Image Generation Based on Soft-Label Dataset Distillation for Medical Data Sharing},
  author={Li, Guang and Togo, Ren and Ogawa, Takahiro and Haseyama, Miki},
  journal={Computer Methods and Programs in Biomedicine},
  volume={227},
  pages={107189},
  year={2022}
}

@article{li2024importance,
  title={Importance-Aware Adaptive Dataset Distillation},
  author={Li, Guang and Togo, Ren and Ogawa, Takahiro and Haseyama, Miki},
  journal={Neural Networks},
  volume={172},
  pages={106154},
  year={2024}
}

@inproceedings{li2024generative,
  title={Generative Dataset Distillation: Balancing Global Structure and Local Details},
  author={Li, Longzhen and Li, Guang and Togo, Ren and Maeda, Keisuke and Ogawa, Takahiro and Haseyama, Miki},
  booktitle={IEEE/CVF Conference on Computer Vision and Pattern Recognition Workshops},
  year={2024}
}

@article{wu2025color,
  title={Dataset Condensation with Color Compensation},
  author={Wu, Huyu and Su, Duo and Hou, Junjie and Li, Guang},
  journal={Transactions on Machine Learning Research},
  year={2025}
}

@inproceedings{zhang2024m3d,
  title={{M3D}: Dataset Condensation by Minimizing Maximum Mean Discrepancy},
  author={Zhang, Hansong and Li, Shikun and Wang, Pengju and Zeng, Dan and Ge, Shiming},
  booktitle={AAAI Conference on Artificial Intelligence},
  year={2024}
}

@inproceedings{wang2025ncfm,
  title={Dataset Distillation with Neural Characteristic Function: A Minmax Perspective},
  author={Wang, Shaobo and Yang, Yicun and Liu, Zhiyuan and Sun, Chenghao and Hu, Xuming and He, Conghui and Zhang, Linfeng},
  booktitle={IEEE/CVF Conference on Computer Vision and Pattern Recognition},
  year={2025}
}

@article{kather2019crc,
  title={Predicting Survival from Colorectal Cancer Histology Slides Using Deep Learning: A Retrospective Multicenter Study},
  author={Kather, Jakob Nikolas and Krisam, Johannes and Charoentong, Pornpimol and Luedde, Tom and Herpel, Esther and Weis, Cleo-Aron and Gaiser, Timo and Marx, Alexander and Valous, Nektarios A. and Ferber, Dyke and Jansen, Lina and Reyes-Aldasoro, Constantino Carlos and Z{\"o}rnig, Inka and J{\"a}ger, Dirk and Brenner, Hermann and Chang-Claude, Jenny and Hoffmeister, Michael and Halama, Niels},
  journal={PLOS Medicine},
  volume={16},
  number={1},
  pages={e1002730},
  year={2019}
}

@article{tolstikhin2017minimax,
  title={Minimax Estimation of Kernel Mean Embeddings},
  author={Tolstikhin, Ilya and Sriperumbudur, Bharath K. and Muandet, Krikamol},
  journal={Journal of Machine Learning Research},
  volume={18},
  number={86},
  pages={1--47},
  year={2017}
}

@inproceedings{chen2024krr,
  title={Provable and Efficient Dataset Distillation for Kernel Ridge Regression},
  author={Chen, Yilan and Huang, Wei and Weng, Tsui-Wei},
  booktitle={Advances in Neural Information Processing Systems},
  year={2024}
}

@inproceedings{dong2022privacy,
  title={Privacy for Free: How Does Dataset Condensation Help Privacy?},
  author={Dong, Tian and Zhao, Bo and Lyu, Lingjuan},
  booktitle={International Conference on Machine Learning},
  year={2022}
}

@article{carlini2022nofreelunch,
  title={No Free Lunch in ``Privacy for Free: How Does Dataset Condensation Help Privacy''},
  author={Carlini, Nicholas and Feldman, Vitaly and Nasr, Milad},
  journal={arXiv preprint arXiv:2209.14987},
  year={2022}
}

@inproceedings{wang2022cafe,
  title={{CAFE}: Learning to Condense Dataset by Aligning Features},
  author={Wang, Kai and Zhao, Bo and Peng, Xiangyu and Zhu, Zheng and Yang, Shuo and Wang, Shuo and Huang, Guan and Bilen, Hakan and Wang, Xinchao and You, Yang},
  booktitle={IEEE/CVF Conference on Computer Vision and Pattern Recognition},
  year={2022}
}

@inproceedings{zhao2023idm,
  title={Improved Distribution Matching for Dataset Condensation},
  author={Zhao, Ganlong and Li, Guanbin and Qin, Yipeng and Yu, Yizhou},
  booktitle={IEEE/CVF Conference on Computer Vision and Pattern Recognition},
  year={2023}
}

@inproceedings{sajedi2023datadam,
  title={{DataDAM}: Efficient Dataset Distillation with Attention Matching},
  author={Sajedi, Ahmad and Khaki, Samir and Amjadian, Ehsan and Liu, Lucy Z. and Lawryshyn, Yuri A. and Plataniotis, Konstantinos N.},
  booktitle={IEEE/CVF International Conference on Computer Vision},
  year={2023}
}

@inproceedings{izzo2023theoretical,
  title={A Theoretical Study of Dataset Distillation},
  author={Izzo, Zachary and Zou, James},
  booktitle={NeurIPS Workshop on Mathematics of Modern Machine Learning},
  year={2023}
}

@inproceedings{zhou2022frepo,
  title={Dataset Distillation using Neural Feature Regression},
  author={Zhou, Yongchao and Nezhadarya, Ehsan and Ba, Jimmy},
  booktitle={Advances in Neural Information Processing Systems},
  year={2022}
}

@article{li2026composition,
  title={The Composition Gap in Dataset Distillation},
  author={Li, Guang and Ogawa, Takahiro and Haseyama, Miki},
  journal={arXiv preprint arXiv:2609.34343},
  year={2026}
}

@inproceedings{peng2026clp,
  title={Closed-Form Linear-Probe Dataset Distillation for Pre-trained Vision Models},
  author={Peng, Bincheng and Li, Guang and Liu, Ping and Ogawa, Takahiro and Haseyama, Miki},
  booktitle={Advances in Neural Information Processing Systems},
  year={2026}
}

@inproceedings{li2026ddranking,
  title={{DD-Ranking}: Rethinking the Evaluation of Dataset Distillation},
  author={Li, Zekai and Zhong, Xinhao and Khaki, Samir and others},
  booktitle={Advances in Neural Information Processing Systems},
  year={2026}
}

@inproceedings{ma2026fd2,
  title={{FD}$^2$: A Dedicated Framework for Fine-Grained Dataset Distillation},
  author={Ma, Hongxu and Li, Guang and Wang, Shijie and Zhou, Dongzhan and Sun, Baoli and Ogawa, Takahiro and Haseyama, Miki and Wang, Zhihui},
  booktitle={European Conference on Computer Vision},
  year={2026}
}

@inproceedings{cai2026evlf,
  title={{EVLF}: Early Vision-Language Fusion for Generative Dataset Distillation},
  author={Cai, Wenqi and Zou, Yawen and Li, Guang and Gu, Chunzhi and Zhang, Chao},
  booktitle={IEEE/CVF Conference on Computer Vision and Pattern Recognition},
  year={2026}
}

@inproceedings{zou2025vlcp,
  title={Dataset Distillation via Vision-Language Category Prototype},
  author={Zou, Yawen and Li, Guang and Su, Duo and Wang, Zi and Yu, Jun and Zhang, Chao},
  booktitle={IEEE/CVF International Conference on Computer Vision},
  year={2025}
}

@inproceedings{ye2025igds,
  title={Information-Guided Diffusion Sampling for Dataset Distillation},
  author={Ye, Linfeng and Hamidi, Shayan Mohajer and Li, Guang and Ogawa, Takahiro and Haseyama, Miki and Plataniotis, Konstantinos N.},
  booktitle={Advances in Neural Information Processing Systems Workshops},
  year={2025}
}

@inproceedings{su2024diffusion,
  title={Generative Dataset Distillation Based on Diffusion Model},
  author={Su, Duo and Hou, Junjie and Li, Guang and Togo, Ren and Song, Rui and Ogawa, Takahiro and Haseyama, Miki},
  booktitle={European Conference on Computer Vision Workshops},
  year={2024}
}

@article{li2024pruning,
  title={Dataset Distillation Using Parameter Pruning},
  author={Li, Guang and Togo, Ren and Ogawa, Takahiro and Haseyama, Miki},
  journal={IEICE Transactions on Fundamentals of Electronics, Communications and Computer Sciences},
  volume={107},
  number={6},
  pages={936--940},
  year={2024}
}

@inproceedings{li2020soft,
  title={Soft-Label Anonymous Gastric {X}-Ray Image Distillation},
  author={Li, Guang and Togo, Ren and Ogawa, Takahiro and Haseyama, Miki},
  booktitle={IEEE International Conference on Image Processing},
  year={2020}
}
\bibliographystyle{tmlr}

\clearpage
\appendix
\section*{Appendix}
\startcontents[appendix]
\printcontents[appendix]{}{1}{\setcounter{tocdepth}{2}}
\vspace{1em}

\section{Proofs}
\label{app:proofs}

The results are proved in the order of the main text, and throughout $x_1, \dots, x_N$ are independent draws from $P$, $Z_i = k(x_i,\cdot) - \mu_P$ are the centered features, and $h = \mu_{P_N} - \mu_P = \frac{1}{N}\sum_{i=1}^N Z_i$ is the sampling error of the source embedding, so that $\E\,Z_i = 0$ and $\E\|Z_i\|^2 = \sigma^2$.

\subsection{Proof of Lemma~\ref{lem:dm}}

\begin{proof}
Expanding the square and exchanging the expectation with the finite sums gives
\begin{equation}
\E_\theta \Big\| \frac{1}{|D|}\sum_{x\in D}\psi_\theta(x) - \frac{1}{|S|}\sum_{s\in S}\psi_\theta(s) \Big\|^2 = \frac{1}{|D|^2}\sum_{x,x'\in D} k(x,x') - \frac{2}{|D||S|}\sum_{x\in D,\,s\in S} k(x,s) + \frac{1}{|S|^2}\sum_{s,s'\in S} k(s,s'),
\end{equation}
which is $\|\mu_{P_D} - \mu_{P_S}\|_{\Hk}^2 = \MMD_k^2(P_D, P_S)$. If the same augmentation $a$ is applied to both sets, the argument applies to the features $\psi_\theta\circ a$, and the kernel becomes $\E_{\theta,a}[\psi_\theta(a(x))^\top\psi_\theta(a(x'))]$. For a fixed network and a minibatch $R$ drawn uniformly from $D$, the gradient of the loss with respect to $S$ is $-2J_S^\top(\bar\psi(R) - \bar\psi(S))$, where $\bar\psi$ denotes a mean feature and $J_S$ the Jacobian of $\bar\psi(S)$. This gradient is linear in $\bar\psi(R)$, whose expectation is $\bar\psi(D)$, so the minibatch gradient is unbiased for the gradient of the full-set loss.
\end{proof}

\subsection{Proof of Theorem~\ref{thm:oracle}}

\begin{proof}
The lower bound holds by the definition of $\mathcal{E}_n$. For any set $S^\circ$ with $n$ images, the triangle inequality and the near-optimality of $S_N$ give
\begin{align}
\MMD(P_{S_N},P) &\le \MMD(P_{S_N},P_N) + \MMD(P_N,P) \notag \\
&\le \MMD(P_{S^\circ},P_N) + \varepsilon + \MMD(P_N,P) \notag \\
&\le \MMD(P_{S^\circ},P) + 2\,\MMD(P_N,P) + \varepsilon.
\end{align}
Taking the infimum over $S^\circ$ gives the upper bound. Since the $Z_i$ are independent with mean zero,
\begin{equation}
\E\,\MMD^2(P_N, P) = \E\|h\|^2 = \frac{1}{N}\E\|Z\|^2 = \frac{1}{N}\big(\E\,k(x,x) - \|\mu_P\|^2\big) = \frac{\sigma^2}{N},
\end{equation}
where $\|\mu_P\|^2 = \E\,k(x,x')$ for independent $x$ and $x'$. The last statement follows from $\E\|h\| \le (\E\|h\|^2)^{1/2}$.
\end{proof}

\subsection{Moments of the Sampling Error}

\begin{lemma}
\label{lem:moment}
If $\E\,k(x,x)^2 < \infty$, then
\begin{equation}
\E\|h\|^4 \le \frac{3\sigma^4}{N^2} + \frac{\E\|Z\|^4}{N^3}.
\end{equation}
Consequently $\E\|h\|^3 = O(N^{-3/2})$, and for every $\delta > 0$ and every $0 \le p \le 4$,
\begin{equation}
\E\big[\|h\|^p\,\mathbf{1}\{\|h\| > \delta\}\big] \le \delta^{p-4}\,\E\|h\|^4 = O(N^{-2}).
\end{equation}
\end{lemma}

\begin{proof}
Write $\|\sum_i Z_i\|^4 = \sum_{i,j,k,l}\langle Z_i, Z_j\rangle\langle Z_k, Z_l\rangle$. A term in which some index appears once has expectation zero. The remaining terms are the $N$ terms with $i=j=k=l$, each with expectation $\E\|Z\|^4$, the $N(N-1)$ terms with $i=j\ne k=l$, each with expectation $\sigma^4$, and the $2N(N-1)$ terms with $i=k\ne j=l$ or $i=l\ne j=k$, each with expectation $\E\langle Z, Z'\rangle^2 = \|\Sigma\|_{\mathrm{HS}}^2 \le \sigma^4$ for an independent copy $Z'$ of $Z$. Dividing by $N^4$ gives the first bound, and $\E\|Z\|^4$ is finite because $\|Z\|^2 \le 2k(x,x) + 2\|\mu_P\|^2$. The second statement follows from $\E\|h\|^3 \le (\E\|h\|^4)^{3/4}$, and the third from $\|h\|^p \le \delta^{p-4}\|h\|^4$ on the event $\|h\| > \delta$.
\end{proof}

\subsection{Proof of Lemma~\ref{lem:perturb}}

\begin{proof}
\emph{Step 1: local coordinates.} By (R) there are a neighborhood $U$ of $0$ in $T$ and a three times continuously differentiable map $g: U \to T^\perp$ with $g(0) = 0$ and $Dg(0) = 0$ such that the points of $\mathcal{M}_n$ near $\mu^\circ$ are
\begin{equation}
y(t) = \mu^\circ + t + g(t), \qquad t \in U, \qquad g(t) = \tfrac12\,\mathrm{II}(t,t) + O(\|t\|^3).
\end{equation}
Since $\mu^\circ$ minimizes the distance to $\mu_P$ over $\mathcal{M}_n$, the residual $r^\circ$ is orthogonal to $T$.

\emph{Step 2: the squared distance to a perturbed target.} For a target $\mu_P + h$, the relations $\langle r^\circ, t\rangle = 0$, $\langle t, g(t)\rangle = 0$ and $2\langle r^\circ, g(t)\rangle = \langle St, t\rangle + O(\|t\|^3)$ give
\begin{equation}
F(t,h) := \|y(t) - \mu_P - h\|^2 = \mathcal{E}_n^2 + \langle t, (I+S)t\rangle - 2\langle \Pi h, t\rangle + \|h\|^2 - 2\langle r^\circ, h\rangle + R(t,h),
\end{equation}
with the remainder $R(t,h) = \|g(t)\|^2 - 2\langle g(t), h\rangle + 2\langle r^\circ, g(t) - \tfrac12\mathrm{II}(t,t)\rangle$. It satisfies
\begin{equation}
R(t,h) = O\big(\|t\|^3 + \|t\|^2\|h\|\big), \qquad \partial_t R(t,h) = O\big(\|t\|^2 + \|t\|\|h\|\big).
\end{equation}

\emph{Step 3: the minimizer.} By (R), a nearest point $G(\mu_P + h)$ converges to $\mu^\circ$ as $h \to 0$. For small $h$ it therefore equals $y(t_h)$ with $t_h \to 0$ in the interior of $U$, so that $\partial_t F(t_h, h) = 0$, that is,
\begin{equation}
(I+S)\,t_h = \Pi h + O\big(\|t_h\|^2 + \|t_h\|\|h\|\big).
\end{equation}
Since $I + S$ is invertible, $\|t_h\| = O(\|h\|)$ and hence $t_h = (I+S)^{-1}\Pi h + O(\|h\|^2)$.

\emph{Step 4: the value.} Setting $h = 0$ in Step 2 gives $\|y(t) - \mu_P\|^2 = \mathcal{E}_n^2 + \langle t, (I+S)t\rangle + O(\|t\|^3)$. Inserting $t = t_h$ from Step 3 gives
\begin{equation}
\|G(\mu_P + h) - \mu_P\|^2 = \mathcal{E}_n^2 + \big\langle \Pi h, (I+S)^{-1}\Pi h\big\rangle + O(\|h\|^3). \qedhere
\end{equation}
\end{proof}

\subsection{Proof of Theorem~\ref{thm:coef}}

\begin{proof}
Write $\Delta(h) = \|G(\mu_P + h) - \mu_P\|^2 - \mathcal{E}_n^2$ for the excess discrepancy and $q(h) = \langle \Pi h, (I+S)^{-1}\Pi h\rangle$ for its quadratic part.

\emph{Step 1: two bounds on the excess.} By Lemma~\ref{lem:perturb} there are $\delta > 0$ and a constant $c$ such that
\begin{equation}
|\Delta(h) - q(h)| \le c\,\|h\|^3 \qquad \text{for } \|h\| \le \delta.
\end{equation}
For every $h$, the nearest-point property gives $\|G(\mu_P + h) - \mu_P\| \le \|G(\mu_P + h) - \mu_P - h\| + \|h\| \le \|\mu^\circ - \mu_P - h\| + \|h\| \le \mathcal{E}_n + 2\|h\|$, and therefore
\begin{equation}
0 \le \Delta(h) \le 4\mathcal{E}_n\|h\| + 4\|h\|^2, \qquad 0 \le q(h) \le \gamma_{\max}\|h\|^2.
\end{equation}

\emph{Step 2: expectation.} By Lemma~\ref{lem:moment}, the event $\|h\| \le \delta$ contributes at most $c\,\E\|h\|^3 = O(N^{-3/2})$ to $\E|\Delta(h) - q(h)|$, and the event $\|h\| > \delta$ contributes $O(N^{-2})$ by the second pair of bounds. Hence $\E\,\Delta(h) = \E\,q(h) + o(1/N)$. Since the $Z_i$ are independent with mean zero,
\begin{equation}
\E\,q(h) = \frac{1}{N}\,\E\big\langle \Pi Z, (I+S)^{-1}\Pi Z\big\rangle = \frac{1}{N}\operatorname{tr}\big((I+S)^{-1}\Pi\Sigma\Pi\big),
\end{equation}
which proves the expansion.

\emph{Step 3: bounds on the coefficient.} The operator $(I+S)^{-1}$ is symmetric on $T$ with eigenvalues between $\gamma_{\min}$ and $\gamma_{\max}$, which gives $\gamma_{\min}\operatorname{tr}(\Pi\Sigma\Pi) \le c_n \le \gamma_{\max}\operatorname{tr}(\Pi\Sigma\Pi)$. The embedding $\mu_S = \frac{1}{n}\sum_{i=1}^n k(s_i,\cdot)$ is a differentiable function of the $nd$ pixel values of $S$, so $T$ has dimension at most $nd$. Ky Fan's maximum principle \citep{fan1949theorem} states that the trace of $\Sigma$ restricted to a subspace of dimension $q$ is at most $\sum_{l\le q}\lambda_l$, which gives $\operatorname{tr}(\Pi\Sigma\Pi) \le \sigma^2\rho(nd)$. Finally, $J\Sigma J^\ast = (I+S)^{-1}\Pi\Sigma\Pi(I+S)^{-1}$ and the cyclic property of the trace give $c_n = \operatorname{tr}\big((I+S)J\Sigma J^\ast\big) = \operatorname{tr}(J\Sigma J^\ast) + \operatorname{tr}(SJ\Sigma J^\ast)$.
\end{proof}

\subsection{Proof of Corollary~\ref{cor:share}}

\begin{proof}
By Steps 1 and 3 of the proof of Lemma~\ref{lem:perturb}, $G(\mu_P + h) = \mu^\circ + Jh + O(\|h\|^2)$ for $\|h\| \le \delta$, and $\|G(\mu_P + h) - \mu_P\| \le \mathcal{E}_n + 2\|h\|$ for every $h$. With Lemma~\ref{lem:moment} this gives $\E\|G(\mu_P + h) - \mu^\circ\|^2 = \E\|Jh\|^2 + o(1/N) = t_n/N + o(1/N)$ and $\|\E\,G(\mu_P + h) - \mu^\circ\| = O(1/N)$, since $\E\,Jh = 0$. The variance of the embedding is the difference of the first quantity and the square of the second, which proves the first statement. For the second, let $X = \Pi\Sigma\Pi$ and $A = (I+S)^{-1}$, so that $c_n = \operatorname{tr}(AX)$, $t_n = \operatorname{tr}(AXA)$ and $\sigma^2\phi_n = \operatorname{tr}(X)$. The Cauchy--Schwarz inequality for the Hilbert--Schmidt inner product gives
\begin{equation}
c_n = \big\langle X^{1/2}, AX^{1/2}\big\rangle_{\mathrm{HS}} \le \big\|X^{1/2}\big\|_{\mathrm{HS}}\,\big\|AX^{1/2}\big\|_{\mathrm{HS}} = \sqrt{\sigma^2\phi_n\,t_n}. \qedhere
\end{equation}
\end{proof}

\subsection{Proof of Theorem~\ref{thm:pca}}

\begin{proof}
\emph{Parts (i) and (ii).} A matrix equals $\frac{1}{n}\sum_{l\le n} s_l s_l^\top$ for some $s_1, \dots, s_n$ exactly when it is positive semidefinite of rank at most $n$. The reachable set $\mathcal{M}_n$ is therefore the set of these matrices, which is closed. The sample second moment $\widehat C_N$ is positive semidefinite, and by the Eckart--Young theorem \citep{eckart1936approximation} retaining its $n$ leading eigenpairs gives a nearest matrix of rank at most $n$ in the Frobenius norm, the truncation $T_n(\widehat C_N)$, which is positive semidefinite and equals $\frac{1}{n}\sum_{l\le n}s_ls_l^\top$ for $s_l = \sqrt{n\hat\omega_l}\,\hat u_l$. Applied to $C$, the same theorem gives $\mathcal{E}_n^2 = \|T_n(C) - C\|_F^2 = \sum_{j>n}\omega_j^2$.

\emph{Part (iii), full rank.} If $n = d$, every positive semidefinite matrix is reachable, so $C_{S_N} = \widehat C_N$ and $\E\,\MMD^2(P_{S_N},P) = \E\|\widehat C_N - C\|_F^2 = \sigma^2/N$, which gives $c_n = \sigma^2$.

\emph{Part (iii), the regularity condition.} Let $n < d$ and $\omega_n > \omega_{n+1}$. Then $T_n(C)$ has rank $n$ and is the unique nearest point of $\mathcal{M}_n$ to $C$, and nearest points of nearby targets converge to it because $\mathcal{M}_n$ is closed in a space of finite dimension. The positive semidefinite matrices of rank $n$ form a smooth embedded submanifold of the symmetric matrices \citep{helmke1995critical}. In the basis $(u_l)$, write symmetric matrices in blocks with respect to the first $n$ and the last $d - n$ coordinates, and let $\Omega_n = \operatorname{diag}(\omega_1, \dots, \omega_n)$. A matrix near $T_n(C)$ with upper-left block $\Omega_n + t_{11}$ and off-diagonal block $t_{12}$ has rank $n$ exactly when its lower-right block equals $t_{12}^\top(\Omega_n + t_{11})^{-1}t_{12}$. The tangent space $T$ therefore consists of the symmetric matrices whose lower-right block vanishes, and the map $g$ of Lemma~\ref{lem:perturb} is
\begin{equation}
g(t) = \begin{pmatrix} 0 & 0 \\ 0 & t_{12}^\top\Omega_n^{-1}t_{12} \end{pmatrix} + O(\|t\|^3).
\end{equation}
The residual is $r^\circ = T_n(C) - C = -\operatorname{diag}(0, \dots, 0, \omega_{n+1}, \dots, \omega_d)$, and $\langle St, t\rangle = 2\langle r^\circ, g(t)\rangle + O(\|t\|^3)$ gives
\begin{equation}
\langle t, (I+S)t\rangle = \sum_{i,j\le n} t_{ij}^2 + 2\sum_{i\le n<j} t_{ij}^2\Big(1 - \frac{\omega_j}{\omega_i}\Big).
\end{equation}
This form is positive definite, so (R) holds.

\emph{Part (iii), the coefficient.} By the last display, $(I+S)^{-1}$ is the identity on the upper-left block and multiplies the entry $t_{ij}$ of the off-diagonal block by $\omega_i/(\omega_i - \omega_j)$. With $h = \widehat C_N - C$ and $h_{ij} = u_i^\top h u_j$,
\begin{equation}
\big\langle \Pi h, (I+S)^{-1}\Pi h\big\rangle = \sum_{i,j\le n} h_{ij}^2 + 2\sum_{i\le n<j} h_{ij}^2\,\frac{\omega_i}{\omega_i - \omega_j}, \qquad N\,\E\,h_{ij}^2 = \operatorname{Var}\big(\langle u_i, x\rangle\langle u_j, x\rangle\big) = v_{ij}.
\end{equation}
The feature $xx^\top$ has a finite fourth moment because $x$ has a finite eighth moment, so Theorem~\ref{thm:coef} applies and gives the formula for $c_n$. The total feature variance is $\sigma^2 = \E\|xx^\top - C\|_F^2 = \sum_{i,j} v_{ij}$. For Gaussian $x$ the coordinates $\langle u_i, x\rangle$ are independent with variances $\omega_i$, which gives $v_{ij} = \omega_i\omega_j$ for $i \ne j$ and $v_{ii} = 2\omega_i^2$.
\end{proof}

\subsection{Proof of Corollary~\ref{cor:accuracy}}

\begin{proof}
Let $\Delta = \MMD^2(P_{S_N},P) - \mathcal{E}_n^2 \ge 0$. By (A), $|a(S_N) - a_n + s_n\Delta| \le \omega_a(\Delta)\,\Delta$ for small $\Delta$, where $a_n$ is the accuracy of the population solution and $\omega_a(t) \to 0$ as $t \to 0$, and accuracy is bounded. By Lemma~\ref{lem:perturb} there are $\delta > 0$ and $c''$ with $\Delta \le c''\|h\|^2$ for $\|h\| \le \delta$. Fix $\varepsilon > 0$ and choose $\eta \le \delta$ such that $\omega_a(\Delta) \le \varepsilon$ whenever $\|h\| \le \eta$. Then
\begin{equation}
\E\,\big|a(S_N) - a_n + s_n\Delta\big| \le \varepsilon\,c''\,\frac{\sigma^2}{N} + O(N^{-2}),
\end{equation}
where the second term bounds the contribution of the event $\|h\| > \eta$ by Lemma~\ref{lem:moment} and the inequality $\Delta \le 4\mathcal{E}_n\|h\| + 4\|h\|^2$. Since $\varepsilon$ is arbitrary, Theorem~\ref{thm:coef} gives
\begin{equation}
\E\,a(S_N) = a_n - s_n\,\E\,\Delta + o\!\left(\frac{1}{N}\right) = a_n - \frac{s_n c_n}{N} + o\!\left(\frac{1}{N}\right),
\end{equation}
and the saturation point follows from $B_n/\Nsat = \tau$.
\end{proof}

\section{Experimental Details}
\label{app:details}

The main CIFAR-10 grid combines the six source sizes and the six synthetic set sizes of Section~\ref{sec:expsetup} with three source subsets and three distillation seeds, and every distilled set is evaluated with three seeds. IPC 5 and 10 use six subsets, and the full training set uses nine distillation seeds. Four configurations have three or six further runs, and all runs are used. The real-image reference is trained on the first three subsets of each source size, which are also used for distillation. The ConvNet has three blocks of 128 channels with group normalization in four groups, where the official configuration uses instance normalization, ReLU, and $2\times 2$ average pooling, which gives 2{,}048 features. DM draws a newly initialized network at every iteration, and the synthetic images are initialized from $n$ source images of the class drawn without replacement and optimized by SGD with a learning rate of 1.0 and momentum of 0.5. The differentiable Siamese augmentation uses color, crop, cutout, flip, scale, and rotation, with one draw per class and iteration shared by the real and the synthetic images. When the source size is smaller than the real minibatch, DM uses all source images of the class at every iteration, so the nominal minibatch of 256 is effectively 100 and 200 at the two smallest source sizes.

Evaluation uses SGD with learning rate 0.01, momentum 0.9, weight decay $5\times 10^{-4}$ and batch size 256, and the learning rate is divided by 10 after 500 of the 1{,}000 epochs. The real-image reference uses the same network and optimizer without augmentation and trains for $10^5/N$ epochs, limited to between 50 and 500, with the learning rate divided by 10 after half of them. The discrepancy is measured with ten random networks of the same architecture with fixed seeds, without augmentation, against all 5{,}000 training images of each class. The spectrum uses the same ten networks and all 50{,}000 training images, with the features centered within each class and the spectrum averaged over the classes.

\section{Distilled Images}
\label{app:images}

\begin{figure}[h]
\centering
\includegraphics[width=0.82\linewidth]{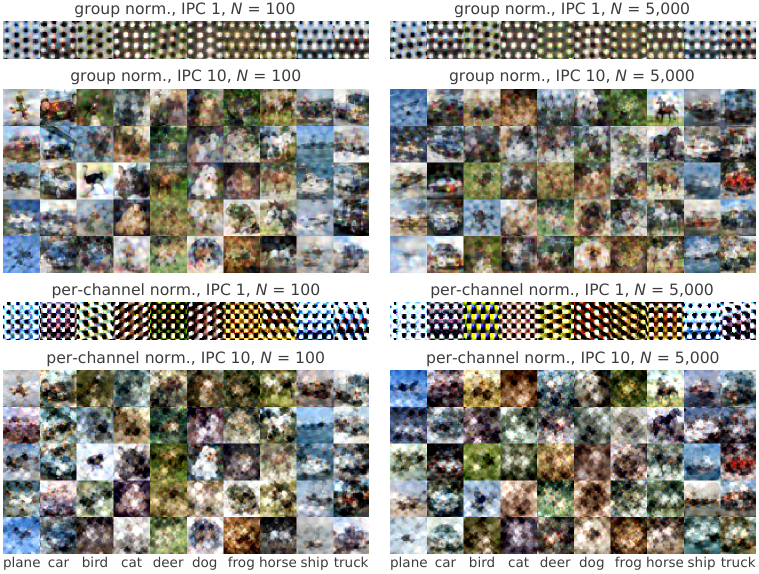}
\caption{\textbf{Distilled images on CIFAR-10.} Sets distilled from 100 (left) and from 5{,}000 (right) source images per class, with group normalization (top) and with the per-channel normalization of the official configuration (bottom). Each column is a class. For IPC 10, the first five images of each class are shown. All sets use the first subset and the first distillation seed.}
\label{fig:gallery}
\end{figure}

Figure~\ref{fig:gallery} shows synthetic sets of the main grid and of the official configuration that were distilled from 100 and from 5{,}000 source images per class. The synthetic images are initialized with real images of the source subset, so the sets at the two source sizes start from different images. At IPC 10, the images keep the coarse layout of a natural image, with colors and textures of their class. At IPC 1 they develop a periodic texture at both source sizes and under both normalization layers. In Figure~\ref{fig:images}, where the initial images are held fixed, the mean absolute pixel difference from the images distilled on the full source set falls from 0.066 at 100 source images per class to 0.035 at 500. Two sets distilled from the full source set with different seeds differ by 0.021, and distillation displaces the images by 0.12 from their initial values.

\section{Fitted Parameters on CIFAR-10}
\label{app:variance}

\begin{figure}[h]
\centering
\includegraphics[width=\linewidth]{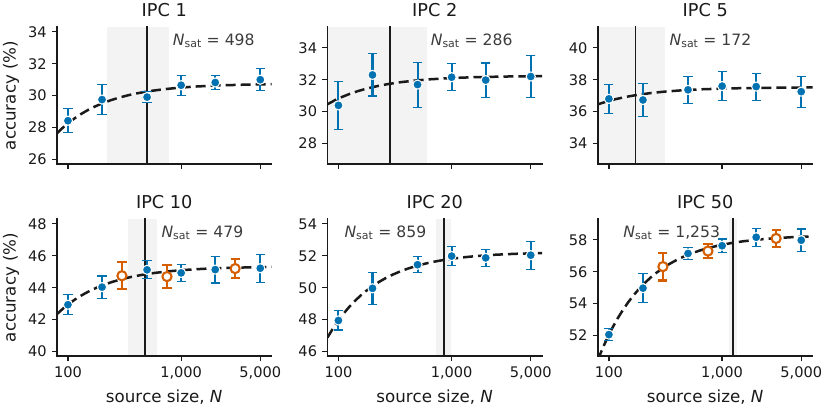}
\caption{\textbf{Accuracy of distilled sets on CIFAR-10 for six synthetic set sizes.} Accuracy against the number of source images per class. Dashed curves show the fit $A_n - B_n/N$. The vertical line and the band mark the saturation point and its 95\% interval. Open orange markers show the held-out source sizes of Table~\ref{tab:heldout}, which the fits do not use. All panels span the same range of accuracy.}
\label{fig:grid}
\end{figure}

At $N = 5{,}000$, the subsets are the same image set, so the independent runs are the nine distillation seeds, and the fits compute the standard error of this source size from the nine seed means. The standard errors of the means treat the runs of a configuration as independent, although runs on the same subset share its sampling, which accounts for 8\% to 49\% of the variance of a run, depending on the IPC. With subset means as the units, the saturation points are 524, 371, 206, 466, 856 and 1{,}275 for IPC 1 to 50, with intervals of [381, 551], [648, 1{,}064] and [1{,}175, 1{,}374] at IPC 10, 20 and 50, and the interval that includes zero is that of IPC 5 instead of IPC 2. The fits of \eqref{eq:fit} are weighted by these standard errors, and the 95\% intervals use a $t$ distribution with four degrees of freedom and are widened by the square root of the reduced chi-square where it exceeds one. Without the smallest source size, the saturation points of IPC 10, 20 and 50 are 467, 852 and 1{,}281. Figure~\ref{fig:grid} shows the accuracy curves with their fits, and Table~\ref{tab:fitsfull} lists the remaining fitted parameters.

\begin{table}[h]
\centering
\caption{\textbf{Further fitted parameters on CIFAR-10.} Sensitivity $B_n$ of the fit $A_n - B_n/N$, floor $b_n$ of the discrepancy, crossover $N^\ast$ of the two error terms, and accuracy cost $\hat s_n$ in points per unit of squared discrepancy with its 95\% interval and the implied sensitivity $\hat s_n c_n$.}
\label{tab:fitsfull}
\small
\begin{tabular}{rccccc}
\toprule
IPC & $B_n$ & $b_n$ & $N^\ast$ & $\hat s_n$ & $\hat s_n c_n$ \\
\midrule
1 & 249 & 363.8 & 5 & 0.119 $\pm$ 0.029 & 229 \\
2 & 143 & 87.9 & 23 & 0.041 $\pm$ 0.047 & 82 \\
5 & 86 & 17.0 & 115 & 0.033 $\pm$ 0.026 & 67 \\
10 & 240 & 6.24 & 303 & 0.106 $\pm$ 0.019 & 214 \\
20 & 430 & 2.77 & 644 & 0.213 $\pm$ 0.027 & 436 \\
50 & 627 & 1.24 & 1{,}225 & 0.308 $\pm$ 0.023 & 619 \\
\bottomrule
\end{tabular}
\end{table}

The accuracy cost of Section~\ref{sec:closure} is estimated by regressing accuracy on the squared discrepancy across all runs of an IPC, with a separate intercept for every distillation seed. Table~\ref{tab:heldout} compares the fitted curves with runs at three source sizes that the fits do not use, with three new subsets and three seeds each. The paired ratio of Appendix~\ref{app:linear} lies between 0.99 and 1.01 at these sizes.

\begin{table}[h]
\centering
\caption{\textbf{Held-out source sizes on CIFAR-10.} Predictions of the fits on the six source sizes of the grid, and means over nine runs.}
\label{tab:heldout}
\small
\begin{tabular}{rrcccc}
\toprule
 & & \multicolumn{2}{c}{Accuracy (\%)} & \multicolumn{2}{c}{Squared discrepancy} \\
\cmidrule(lr){3-4}\cmidrule(lr){5-6}
IPC & $N$ & Predicted & Measured & Predicted & Measured \\
\midrule
10 & 300 & 44.52 & 44.73 & 12.55 & 12.61 \\
10 & 750 & 45.00 & 44.68 & 8.52 & 8.40 \\
10 & 3{,}000 & 45.24 & 45.18 & 6.51 & 6.50 \\
50 & 300 & 56.21 & 56.31 & 7.54 & 7.59 \\
50 & 750 & 57.47 & 57.28 & 3.52 & 3.44 \\
50 & 3{,}000 & 58.09 & 58.07 & 1.51 & 1.51 \\
\bottomrule
\end{tabular}
\end{table}

\section{Normalization Layer}
\label{app:norm}

Table~\ref{tab:norm} gives the accuracy of every configuration with the per-channel normalization of the official DM code, with all other settings as in Appendix~\ref{app:details}. As in the main grid, the fits use 100 to 5{,}000 source images per class. The fitted ceilings are 48.84\% and 62.81\%, and the sensitivities are 267 and 839 for IPC 10 and 50, and the 95\% intervals of the two saturation points are [390, 678] and [1{,}592, 1{,}766]. At IPC 5 and 20, with the same numbers of subsets and seeds, accuracy rises from 40.40\% to 42.77\% and from 51.16\% to 56.26\% between 100 and 5{,}000 source images per class, and the saturation points are 428 and 1{,}020, with intervals [336, 520] and [856, 1{,}183]. At IPC 20, accuracy still rises by 0.71 points between 2{,}000 and 5{,}000 source images per class, more than the fitted curve. Without the smallest source size, the saturation points of IPC 10 and 50 are 257 and 1{,}714, and the interval at IPC 10 includes zero.

\begin{table}[h]
\centering
\caption{\textbf{Accuracy and discrepancy in the official DM configuration on CIFAR-10.} Test accuracy (\%) and mean squared distance of the synthetic sets to the full class. At 100 to 2{,}000 source images per class, the values are means over three subsets, with the standard deviation of the subset means for the accuracy, and elsewhere means over three distillation seeds on one subset, with their standard deviation. IPC 50 requires at least 50 source images per class.}
\label{tab:norm}
\small
\begin{tabular}{rcccc}
\toprule
 & \multicolumn{2}{c}{Accuracy (\%)} & \multicolumn{2}{c}{Squared distance} \\
\cmidrule(lr){2-3}\cmidrule(lr){4-5}
Source images per class & IPC 10 & IPC 50 & IPC 10 & IPC 50 \\
\midrule
20 & 37.76 $\pm$ 0.17 & -- & 143.72 & -- \\
50 & 43.23 $\pm$ 0.27 & 49.60 $\pm$ 0.19 & 79.18 & 56.73 \\
100 & 46.07 $\pm$ 0.21 & 54.64 $\pm$ 0.27 & 52.28 & 30.90 \\
200 & 48.10 $\pm$ 0.37 & 58.53 $\pm$ 0.11 & 37.13 & 15.96 \\
500 & 48.48 $\pm$ 0.17 & 61.35 $\pm$ 0.27 & 30.68 & 9.29 \\
1{,}000 & 48.55 $\pm$ 0.05 & 61.91 $\pm$ 0.19 & 28.17 & 6.69 \\
2{,}000 & 48.85 $\pm$ 0.27 & 62.37 $\pm$ 0.07 & 26.97 & 5.55 \\
5{,}000 & 49.31 $\pm$ 0.59 & 62.70 $\pm$ 0.10 & 26.41 & 4.93 \\
\bottomrule
\end{tabular}
\end{table}

Table~\ref{tab:norm} also gives the squared distance of the synthetic sets to the full class, measured as in Section~\ref{sec:inherit} with ten random networks that use per-channel normalization, for which the total feature variance is $\sigma^2 = 2{,}653$. Its decomposition is fitted on the subset means with their standard errors, as for the accuracy. The ratio $c_n/\sigma^2$ is $0.93 \pm 0.10$ and $0.89 \pm 0.10$ at IPC 10 and 50, somewhat below the values of the main grid, and the linear response $t_n/\sigma^2$ is 0.95 and 0.94, so the curvature term of $-0.02$ and $-0.04$ is not distinguishable from zero. The paired ratio of Appendix~\ref{app:linear} is 0.92 and 0.97. The bounds on the tangent share are 0.91 and 0.85 at the point estimates, and 0.73 and 0.67 after allowing for the error of both estimates. The sampling coefficient thus arises mainly from the tangential response under both normalization layers.

\section{Further Measurements of the Sampling Coefficient}
\label{app:further}

\subsection{Discrepancy with the Training Augmentation}
\label{app:kernel}

With the augmentation of training in the kernel, as 20 draws of differentiable Siamese augmentation that the real and the synthetic images share (Lemma~\ref{lem:dm}), the total feature variance is 2{,}070 against 2{,}091 without it. The ratio $c_n/\sigma^2$ is then 0.98, 0.97 and 0.95 for IPC 1, 10 and 50, against 0.94, 0.98 and 0.96 without augmentation on the same 54 sets per IPC, and the floor is 4\% to 8\% higher. With 40 random networks instead of ten and no augmentation, the ratio changes by at most 0.007 and the floor by less than 2\%.

\subsection{Linear Response and Curvature Term}
\label{app:linear}

Table~\ref{tab:linear} separates the sampling coefficient of the main grid into the linear response $t_n$ of Corollary~\ref{cor:share} and the curvature term $c_n - t_n$. For every IPC and every source size below the full dataset, the nine class embeddings of the distilled sets, from three subsets and three seeds, are decomposed into components for the subset, the seed and their interaction, summed over the coordinates of the embedding and over the classes. The sampling coefficient in this table is estimated on these runs and therefore differs slightly from Table~\ref{tab:fits}, which uses all runs. The subset component divided by $1/N - 1/M$ estimates $t_n$, and the table gives its mean over the five source sizes with the 95\% interval from their spread. The last two columns give the bound $c_n^2/(\sigma^2 t_n)$ on the tangent share at the point estimates and a conservative lower bound that adds the relative errors of the two estimates, since both come from the same synthetic sets. With one image per class, the estimate of $t_n$ is too noisy to give a bound.

\begin{table}[h]
\centering
\caption{\textbf{Linear response and curvature term on CIFAR-10.} Linear response $t_n$ and curvature term of the sampling coefficient, relative to $\sigma^2$, with their 95\% intervals, the paired ratio $\sum\langle\delta, h\rangle/\sum\|h\|^2$, and the bound on the tangent share at the point estimates and as a conservative lower bound.}
\label{tab:linear}
\small
\begin{tabular}{rcccccc}
\toprule
IPC & $t_n/\sigma^2$ & $c_n/\sigma^2$ & $(c_n - t_n)/\sigma^2$ & Paired ratio & Bound on $\phi_n$ & Lower bound \\
\midrule
2 & 1.24 $\pm$ 0.29 & 0.96 & $-$0.28 $\pm$ 0.33 & 1.03 & 0.74 & 0.49 \\
5 & 1.07 $\pm$ 0.14 & 0.96 & $-$0.11 $\pm$ 0.15 & 1.01 & 0.86 & 0.70 \\
10 & 1.01 $\pm$ 0.12 & 0.98 & $-$0.03 $\pm$ 0.14 & 1.00 & 0.95 & 0.78 \\
20 & 1.00 $\pm$ 0.12 & 0.98 & $-$0.02 $\pm$ 0.12 & 1.00 & 0.96 & 0.82 \\
50 & 0.99 $\pm$ 0.11 & 0.96 & $-$0.03 $\pm$ 0.12 & 1.00 & 0.92 & 0.79 \\
\bottomrule
\end{tabular}
\end{table}

\begin{figure}[h]
\centering
\includegraphics[width=\linewidth]{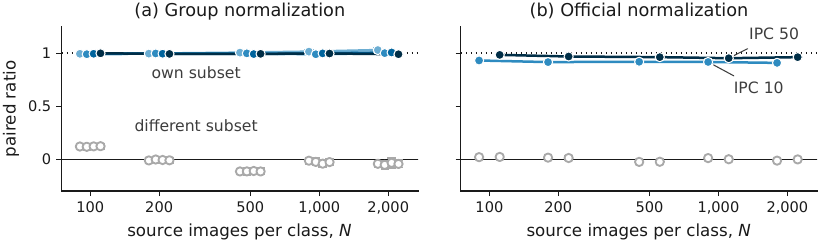}
\caption{\textbf{Paired ratio on CIFAR-10.} The ratio $\sum\langle\delta, h\rangle/\sum\|h\|^2$ against the source size, with every distilled set paired with its own source subset (blue) and with a different subset (gray). (a) IPC 5, 10, 20 and 50, from light to dark. (b) IPC 10 and 50. Error bars show the standard error over three subsets.}
\label{fig:paired}
\end{figure}

The paired ratio of Table~\ref{tab:linear} compares every distilled set with its own source subset. The offsets $h$ and $\delta$ are those of Section~\ref{sec:inherit}, computed for each class and summed over the classes. In the nearest-point model, $\delta = Jh$ to first order. For a subset drawn without replacement from the $M$ images of a class, $\E\langle\delta, h\rangle$ and $\E\|h\|^2$ are $\operatorname{tr}(J\Sigma) = c_n$ and $\sigma^2$ times the same factor $(1/N - 1/M)\,M/(M-1)$, so the ratio $\sum\langle\delta, h\rangle/\sum\|h\|^2$ estimates $c_n/\sigma^2$, and the measured ratios lie inside the intervals of the sampling coefficient in Table~\ref{tab:fits}. Figure~\ref{fig:paired} shows the ratio at every source size. From five images per class on, it lies between 0.99 and 1.03, and pairing $\delta$ with the offset of a different subset gives values between $-0.12$ and $0.12$, with a mean of $-0.02$ to $-0.01$ over the source sizes. In a least-squares regression of $\delta$ on $h$ and on the offset $e$ of the initial synthetic images from their subset, the coefficient of $h$ is 1.01, 0.99, 1.00 and 1.00 for 5, 10, 20 and 50 images per class and that of $e$ is at most 0.03, and with the official normalization the two are 0.92 and 0.97 against 0.02 and 0.08.

\subsection{Real Minibatch and Number of Iterations}
\label{sec:batch}

DM draws 256 real images per class at each iteration, and the saturation point of IPC 10 is of the same order. Lemma~\ref{lem:dm} predicts that the minibatch size changes the optimization noise but not the objective, and the data agree. With 64 real images per class, the saturation point is 609 images per class, against 619 for the minibatch of 256 fitted on the same four source sizes and the same subset. The number of iterations does not limit accuracy, and it does not change the dependence of the discrepancy on the source size. Table~\ref{tab:iters} compares 20{,}000 and 40{,}000 iterations at IPC 10 on the same subsets and seeds. Accuracy changes by at most 0.4 points, about one standard error. The squared discrepancy falls by 0.42 to 0.46 at every source size, including the full training set, so the additional iterations lower the floor $b_n$. The subset component of the embedding variance, divided by $1/N - 1/M$, changes by $-0.002 \pm 0.003$ in units of $\sigma^2$ when pooled over the three source sizes below the full training set.

\begin{table}[h]
\centering
\caption{\textbf{20{,}000 against 40{,}000 iterations at IPC 10.} Test accuracy (\%) with the standard error over three subsets, squared discrepancy to the class with the standard error of the paired difference, and the subset component of the embedding variance divided by $\sigma^2(1/N - 1/M)$. At 5{,}000 source images per class, the standard error is over the three seeds, and the subset component is not defined.}
\label{tab:iters}
\small
\begin{tabular}{rccccccc}
\toprule
 & \multicolumn{2}{c}{Accuracy (\%)} & \multicolumn{3}{c}{Squared discrepancy} & \multicolumn{2}{c}{Subset component} \\
\cmidrule(lr){2-3}\cmidrule(lr){4-6}\cmidrule(lr){7-8}
$N$ & 20{,}000 & 40{,}000 & 20{,}000 & 40{,}000 & Difference & 20{,}000 & 40{,}000 \\
\midrule
200 & 44.17 $\pm$ 0.34 & 44.16 $\pm$ 0.42 & 15.38 & 14.95 & $-$0.43 $\pm$ 0.02 & 0.955 & 0.958 \\
500 & 45.42 $\pm$ 0.31 & 45.03 $\pm$ 0.32 & 10.00 & 9.55 & $-$0.46 $\pm$ 0.03 & 1.156 & 1.150 \\
2{,}000 & 45.03 $\pm$ 0.29 & 44.78 $\pm$ 0.32 & 6.83 & 6.38 & $-$0.44 $\pm$ 0.01 & 1.037 & 1.034 \\
5{,}000 & 44.73 $\pm$ 0.64 & 44.39 $\pm$ 0.53 & 6.24 & 5.82 & $-$0.42 $\pm$ 0.03 & -- & -- \\
\bottomrule
\end{tabular}
\end{table}

\section{CIFAR-100}
\label{app:cifar100}

Table~\ref{tab:cifar100} reports CIFAR-100, which has 500 training images per class, for 1, 10, and 50 images per class and 50, 100, 200, and 500 source images per class. These runs use one subset per source size and three distillation seeds, with the settings of Appendix~\ref{app:details}, including group normalization. At IPC 1 and 10 accuracy changes by less than one point over the whole range. At IPC 50, accuracy rises by 6.6 points from 50 to 500 source images per class. The fitted sensitivity is 377, and the saturation point of 753 images per class exceeds the 500 images of a class, so at the full training set the fitted accuracy is still 0.75 points below its ceiling. The paired ratio of Appendix~\ref{app:linear}, measured with ten random networks as in Section~\ref{sec:inherit}, is 1.10, 1.00 and 1.00 for IPC 1, 10 and 50, and at most 0.03 when the sets are paired with a newly drawn subset of the same size. At IPC 50, it excludes 50 source images per class, where the distilled set is the subset itself.

With the per-channel normalization of the published results \citep{zhao2023dm}, IPC 10 from the full training set reaches $29.56 \pm 0.09$\%, against the published 29.7\%.

\begin{table}[h]
\centering
\caption{\textbf{Test accuracy (\%) on CIFAR-100.} Mean and standard deviation over three distillation seeds.}
\label{tab:cifar100}
\small
\begin{tabular}{lcccc}
\toprule
Source images per class & 50 & 100 & 200 & 500 \\
\midrule
IPC 1 & 11.24 $\pm$ 0.27 & 11.80 $\pm$ 0.14 & 11.87 $\pm$ 0.11 & 12.04 $\pm$ 0.40 \\
IPC 10 & 23.22 $\pm$ 0.34 & 23.65 $\pm$ 0.13 & 23.81 $\pm$ 0.05 & 23.67 $\pm$ 0.07 \\
IPC 50 & 34.53 $\pm$ 0.17 & 38.23 $\pm$ 0.17 & 40.44 $\pm$ 0.17 & 41.14 $\pm$ 0.17 \\
\bottomrule
\end{tabular}
\end{table}

\begin{figure}[!b]
\centering
\includegraphics[width=\linewidth]{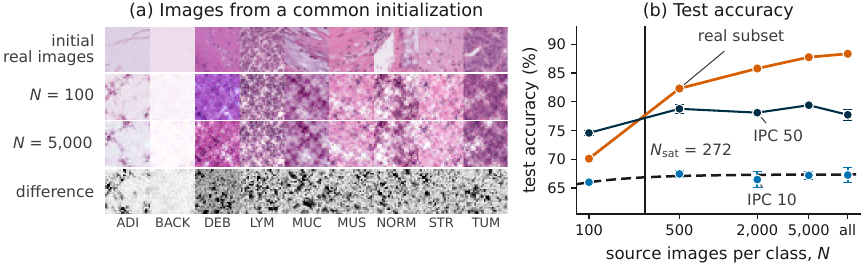}
\caption{\textbf{PathMNIST.} (a) First image of each tissue class at IPC 10, distilled from the same initial images and from 100 or 5{,}000 source images per class, and their absolute pixel difference on the grayscale of Figure~\ref{fig:images}. (b) Test accuracy for the real subset (orange) and for distilled sets (blue), with the fit and the saturation point of IPC 10. Error bars show the standard deviation over three distillation seeds.}
\label{fig:pathmnist}
\end{figure}

\section{PathMNIST}
\label{app:pathmnist}

Figure~\ref{fig:pathmnist} reports PathMNIST \citep{yang2023medmnist}, which contains $28 \times 28$ images of colorectal histology \citep{kather2019crc} in nine tissue classes, with 7{,}886 to 12{,}885 training images per class and a test set from a different clinical center. Distilled sets have been proposed for sharing medical images \citep{li2022compressed}. These runs use the official DM configuration with per-channel normalization, with the classifier layer of the ConvNet adapted to the input size, one subset per source size, and three distillation seeds. Training on the real subset improves accuracy from 70.1\% to 88.3\% between 100 source images per class and the complete training set. The distilled sets gain 1.4 points at IPC 10 and 4.2 points at IPC 50 between 100 and 500 source images per class and show no trend from there on. At 100, 500, 2{,}000 and 5{,}000 source images per class and with the complete training set, accuracy is 66.0\%, 67.5\%, 66.5\%, 67.2\% and 67.3\% at IPC 10 and 74.6\%, 78.8\%, 78.1\%, 79.4\% and 77.7\% at IPC 50. At IPC 10, the fit of \eqref{eq:fit} gives a saturation point of about 270 source images per class, 3\% of the mean class size, from a fitted sensitivity of 136. With the initial images held fixed at IPC 10, the mean absolute pixel difference from the images distilled on 5{,}000 source images per class falls from 0.076 at 100 source images per class to 0.056 at 500, and distillation displaces the images by 0.08 to 0.09 from their initial values. Measured with per-channel normalization, the paired ratio of Appendix~\ref{app:linear} is 0.88 and 0.95 at IPC 10 and 50, against 0.92 and 0.97 on CIFAR-10, and $-0.04$ and $-0.03$ for a newly drawn subset of the same size.

\section{Details of the Controlled Experiments}
\label{app:controlled}

\subsection{The Solvable Case}
\label{app:solvable}

The simulation in Section~\ref{sec:controlled} averages 2{,}000 source samples of size $N = 100{,}000$ for every spectrum and number of synthetic points, with standard errors of at most $0.025\,\sigma^2$. Table~\ref{tab:realpca} gives the same comparison on the CIFAR-10 features of Section~\ref{sec:controlled}, a fixed Gaussian random projection of the 2{,}048-dimensional embeddings to 64 dimensions. For each class, the prediction of Theorem~\ref{thm:pca} is computed from the eigenvalues of the second moment and from the variances $v_{ij}$ over the 5{,}000 images. The measured coefficient averages the excess discrepancy over 2{,}000 subsets drawn without replacement and divides it by $(1/N - 1/M)\,M/(M-1)$ with $M = 5{,}000$. The mean relative error of a class falls from 3.9\% at $N = 100$ to 0.6\% at $N = 2{,}000$.

\begin{table}[h]
\centering
\caption{\textbf{Second-moment matching on CIFAR-10 features.} Sampling coefficient $c_n/\sigma^2$ averaged over the ten classes. Closed form of Theorem~\ref{thm:pca}, flat-case value $\phi_n$, and measurement at five source sizes.}
\label{tab:realpca}
\small
\begin{tabular}{rccccccc}
\toprule
 & & & \multicolumn{5}{c}{Measured at $N$} \\
$n$ & Closed form & Flat case & 100 & 200 & 500 & 1{,}000 & 2{,}000 \\
\midrule
1 & 0.491 & 0.320 & 0.494 & 0.505 & 0.510 & 0.500 & 0.488 \\
2 & 0.669 & 0.501 & 0.691 & 0.685 & 0.679 & 0.677 & 0.666 \\
5 & 0.935 & 0.751 & 0.923 & 0.927 & 0.928 & 0.936 & 0.938 \\
10 & 1.010 & 0.896 & 0.999 & 1.005 & 1.007 & 1.011 & 1.008 \\
20 & 1.026 & 0.972 & 1.011 & 1.019 & 1.022 & 1.025 & 1.023 \\
\bottomrule
\end{tabular}
\end{table}

\subsection{Random ReLU Features}
\label{app:gauss}

The experiment uses ten Gaussian classes in 256 dimensions, with covariance eigenvalues decaying as $l^{-\alpha}$ for $\alpha \in \{1.3, 1.6, 2.0, 3.0\}$. The features come from ten random two-layer ReLU networks of width 1{,}024, and the synthetic points are optimized directly in input space to minimize the kernel discrepancy. The grid covers $n \in \{1, 2, 5, 10, 20, 50\}$ and eight source sizes from 10 to 5{,}000 per class, with five seeds. The upper bound of Theorem~\ref{thm:oracle} is satisfied in all 960 runs. Fitted against $1/N$, the sampling coefficient changes by a factor of 1.2 to 2.0 between one and fifty synthetic points for every spectrum, while the approximation error falls by four orders of magnitude. With one synthetic point, the ratio $c_n/\sigma^2$ lies between 0.54 and 0.82 and from two points on between 0.92 and 1.17. At $n = 2$ it is 1.06 to 1.17, against estimated flat-case bounds of 0.87 to 1.00.

\end{document}